\documentclass[11pt,a4paper]{article}
\usepackage[margin=24mm]{geometry}
\usepackage{amsmath,amssymb,booktabs,tabularx,array,graphicx,xcolor,tikz,natbib,hyperref,microtype}
\usetikzlibrary{arrows.meta,positioning,fit}
\definecolor{navy}{HTML}{193C54}\definecolor{teal}{HTML}{176C70}\definecolor{pale}{HTML}{EDF5F5}
\hypersetup{colorlinks=true,linkcolor=navy,citecolor=teal,urlcolor=teal}
\newcolumntype{Y}{>{\raggedright\arraybackslash}X}
\newcommand{\E}{\mathbb{E}}
\tikzset{block/.style={draw=teal,fill=pale,rounded corners=3pt,align=center,minimum height=12mm,text width=43mm,font=\small},arr/.style={-{Stealth[length=2mm]},thick,draw=navy}}
\title{\textbf{Contact-Centric Intelligence for Physical AI: Action-Dependent Perception, Embodied Learning, and Predictive Robotic Manipulation}}
\author{Mohsen Kaboli\\\small RoboTac Lab, Eindhoven University of Technology, Eindhoven, The Netherlands\\\small BMW Group, Munich, Germany\\\small \texttt{m.kaboli@tue.nl}}
\date{}
\begin{document}\maketitle
\begin{abstract}
Robots must acquire physical information through contact and use it to regulate subsequent actions. Tactile measurements of geometry, loading, deformation and friction depend on the exploratory motion, transduction mechanism and robot embodiment. This narrative review examines that dependency across active and interactive perception, multimodal representation learning, grasping and dexterous manipulation, foundation models and action-conditioned world models. We formulate tactile inference as a partially observable interaction problem and organize the literature by measurable physical quantities, learning objectives and decision-making capabilities. Particular attention is given to the limits of optical tactile interfaces, distributed sensing, and the distinction between semantic transfer and prediction of physical consequences. We identify evaluation requirements for comparing sensing and learning systems under controlled interventions, sensor shifts and real-time control constraints. The resulting framework treats touch as evidence generated through action, rather than as an independent input to a general-purpose model.
\end{abstract}
\noindent\textbf{Keywords:} Physical AI; embodied AI; tactile intelligence; active perception; interactive perception; robot learning; foundation models; world models; grasping; dexterous manipulation.
\section{Introduction}
The physical competence of a robot cannot be inferred solely from its ability to recognize objects or interpret language. A robot that identifies a cup may still fail to lift it without crushing its walls or allowing it to slip. An agent that predicts a plausible insertion trajectory may fail when a small geometric discrepancy changes the contact mode. The missing information is often not semantic but mechanical: which contacts exist, how forces are transmitted, which constraints are active and how the environment responds to intervention. Manipulation is therefore a problem of inference and control under uncertain, evolving physical constraints \citep{Billard2019,Cui2021}.

Touch provides evidence at the interface where these constraints arise. Unlike an external image, a tactile measurement typically requires contact or a deliberate sensing motion. A stationary indentation, a lateral sweep and a controlled lift can reveal different properties of the same object. Furthermore, what is measurable depends on the compliance, placement, bandwidth and transduction mechanism of the sensor. These observations motivate a shift from treating tactile data as an independent input channel toward understanding it as the outcome of an embodied experiment.

This review takes the physical interaction loop as its organizing unit. We ask how sensing and embodiment determine observability; how a robot can select informative actions; how experience can support transferable physical inference; and how predictive models and policies can cooperate under uncertainty. This perspective connects earlier robotic skin and active exploration research \citep{Dahiya2010,Kaboli2017,Feng2018,Kaboli2019} with modern pretraining and manipulation models.

Physical AI is used here as an umbrella term for AI operating under real physical dynamics and constraints. Embodied AI emphasizes the role of a situated agent, its morphology and sensorimotor coupling. These concepts overlap; neither implies that tactile sensing is universally necessary. The scientific question is when contact evidence adds information or control authority that other modalities cannot provide sufficiently reliably.

Our contributions are conceptual: (i) an action-dependent formulation of tactile inference; (ii) a task- and embodiment-aware account of sensing; (iii) a taxonomy separating information acquisition, representation, learning, policy and prediction; (iv) a distinction between foundation-scale transfer and world-model prediction; and (v) a proposed evaluation and research roadmap. These contributions are hypotheses and organizing principles, not claims of new experimental validation.

The closest related surveys emphasize complementary units of analysis: tactile sensing and action \citep{Li2020}, manipulation learning \citep{Kroemer2021}, tactile grasping \citep{LiGrasp2024}, multimodal fusion \citep{Cao2026}, and adaptive dexterous hands \citep{Ahmed2026}. We treat observability, physical intervention, transferable inference and decision utility as linked axes. This is a proposed synthesis, not a claim that earlier surveys ignore physical interaction. In particular, the distinction between active perception and interactive perception has a long history \citep{Bajcsy1988,Bohg2017}; scaling these principles is the research gap, not their rediscovery.

\section{Scientific foundations: action, embodiment and contact}
Historical work on tactile feedback and manipulation \citep{Howe1993,Johansson2009} already motivates a closed perception--action loop. The review by \citet{Li2020} explicitly links tactile information with perception and action, while broader manipulation reviews and perspectives \citep{Kroemer2021,Lepora2024,Luo2025} help position the present framework in the evolution of robot learning. The new challenge is to scale these principles without losing the structure of the physical interaction.

\subsection{An interaction-dependent observation model}
Let $x_t$ denote dynamic physical state (object pose, velocity, deformation and contact mode), $\eta$ relatively persistent properties (mass, stiffness and friction), $e$ embodiment, and $\psi$ sensor characteristics. With commanded action $a_t$ and realized actuation $u_t$, an interaction can be represented as
\begin{align}
u_t&\sim p(u_t\mid a_t,x_t,e),\\
x_{t+1}&\sim p(x_{t+1}\mid x_t,u_t,\eta,e),\\
y_{t+1}^{T}&\sim p(y^T\mid x_{t+1},u_t,\eta,e,\psi).
\end{align}
The distinction between commands and realized motion matters: a commanded displacement may instead generate force if the robot is constrained. Sensor response can additionally depend on history, temperature, hysteresis and drift. These variables should be represented explicitly when they materially affect inference.

For example, the observation of a contact patch under unknown normal load cannot uniquely identify material stiffness. A force-displacement trajectory under controlled loading may reduce the ambiguity, but geometry, boundary conditions and sensor compliance remain confounders. Similarly, tangential force during sticking provides only a lower bound on the static friction coefficient under a Coulomb model; incipient slip provides stronger evidence. No representation objective can recover information that the measurement and interaction never made observable.
\subsection{Belief, observability and information acquisition}
Let $h_t=(y_{0:t},a_{0:t-1})$ include synchronized visual, tactile and proprioceptive observations. The belief $b_t(x,\eta)=p(x_t=x,\eta\mid h_t,e,\psi)$ is a sufficient information state under the assumed model. A Bayesian update combines prediction and new evidence:
\begin{equation}
b_{t+1}(x',\eta)\propto p(y_{t+1}\mid x',a_t,\eta,e,\psi)\int p(x'\mid x,a_t,\eta,e)b_t(x,\eta)\,dx.
\end{equation}
In practice, the belief may be represented by particles, Gaussian approximations, recurrent networks or learned latent distributions. Its adequacy should be assessed by calibration and action utility, not only reconstruction accuracy. This is a partially observable control problem: a robot must sometimes act to improve the information state before completing the task.
\begin{figure}[htbp]\centering
\begin{tikzpicture}[node distance=10mm and 12mm]
\node[block] (world) {Physical world\\contact dynamics};
\node[block,right=of world] (sense) {Embodied sensing\\touch, vision, motion};
\node[block,below=of sense] (belief) {Physical belief\\state and uncertainty};
\node[block,below=of belief] (model) {Predictive model\\candidate outcomes};
\node[block,left=of model] (plan) {Action selection\\task and information};
\node[block,above=of plan] (control) {Feedback control\\realized interaction};
\draw[arr] (world)--(sense);\draw[arr](sense)--(belief);\draw[arr](belief)--(model);\draw[arr](model)--(plan);\draw[arr](plan)--(control);\draw[arr](control)--(world);\draw[arr,dashed](belief)--(control);
\end{tikzpicture}
\caption{Proposed interaction loop. The embodiment and sensor interface constrain evidence; candidate actions shape future evidence and physical outcomes. Dashed connection denotes direct feedback regulation.}\label{fig:loop}
\end{figure}
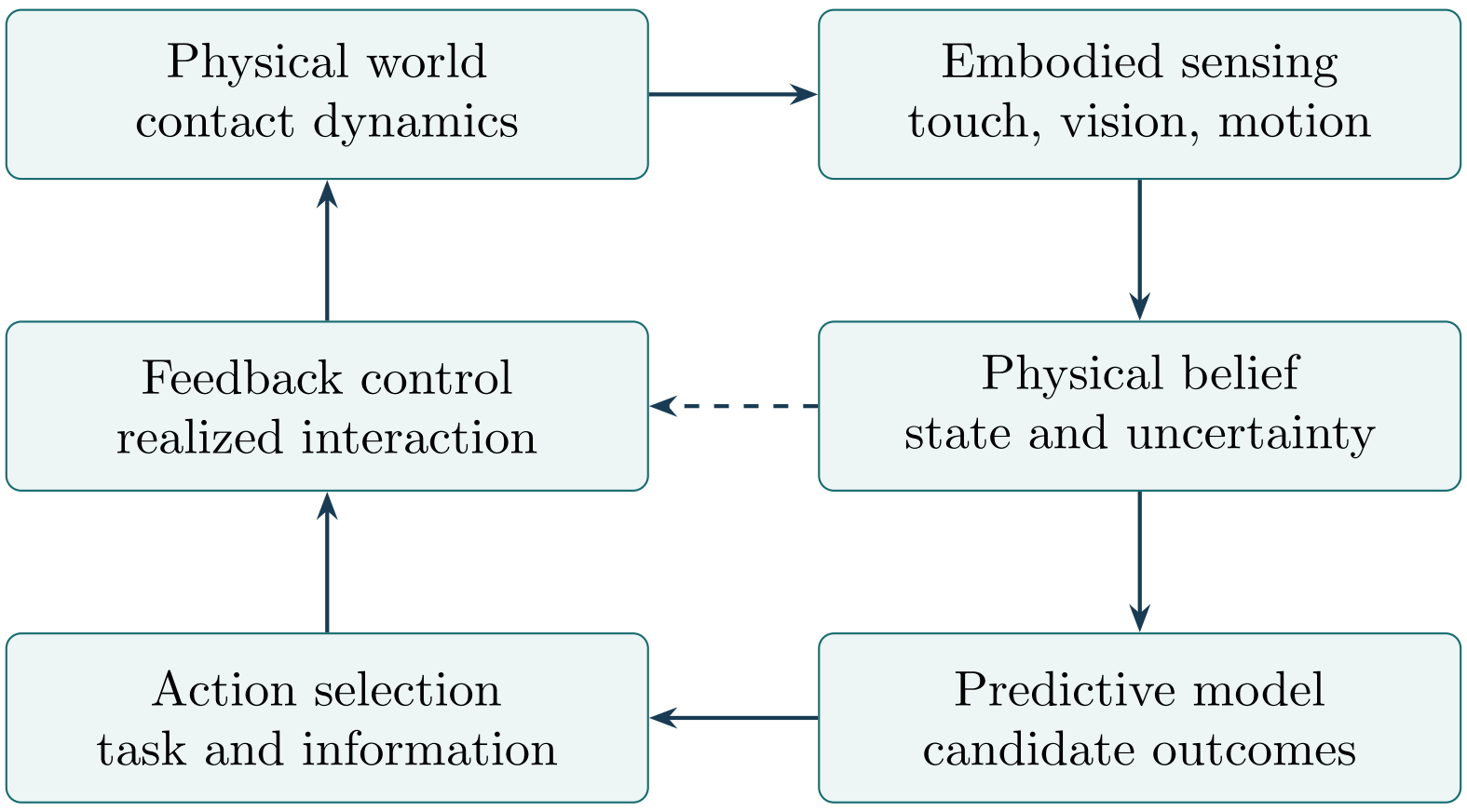
\subsection{Embodiment is more than a domain label}
Morphology determines reachable contacts, force transmission and action feasibility. A fingertip sensor can provide detailed local evidence while an arm skin may detect contact anywhere along a link. A compliant hand changes both the mechanics of grasp formation and the observations generated by it. Consequently, cross-embodiment transfer requires two distinct mappings: correspondence between physical evidence and correspondence between feasible actions. Transferring an encoder alone does not establish transfer of a skill.
\subsection{Exploratory procedures and identifiability}
Human exploratory procedures illustrate the relationship between action and sensed property \citep{Lederman1987}. Pressing, lateral motion and enclosure produce different mechanical evidence; the correspondence is not one-to-one when geometry and loading are uncertain. Reliability-weighted integration of touch and vision provides a useful conceptual baseline \citep{Ernst2002}, but robotic contact introduces correlated errors because both modalities depend on the same action and geometry. Independent Gaussian noise models may therefore underestimate uncertainty. For a parameter vector $\eta$, local information can be characterized by the Fisher matrix $\mathcal I(\eta)=\E[(\nabla_\eta\log p(y\mid\eta,a))(\nabla_\eta\log p(y\mid\eta,a))^\top]$. Singular directions identify locally ambiguous parameters. Action selection can improve conditioning, subject to safe force and motion limits; global identifiability requires additional analysis.

\subsection{Biological touch and mechanics as design constraints}
Human exploratory procedures are adapted to the property being estimated: lateral motion is useful for texture, pressure for hardness and enclosure for gross shape \citep{Lederman1987}. This is not a recipe for copying human hands; it establishes a functional principle that the stimulus and the sensing mechanism must be considered together. Rapidly adapting tactile channels emphasize transients, whereas sustained responses provide different information about contact and loading \citep{Johansson2009}. A robotic design can implement analogous complementary channels using pressure arrays, vibration transducers or optical deformation measurements. The relevant comparison is information available at the time of a decision, not similarity to a biological receptor.

For a point contact under a Coulomb approximation, admissible tangential forces satisfy $\|f_{\rm tan}\|\leq \mu f_n$, with $f_n\geq 0$. During sticking the observation establishes a bound, not a unique friction estimate. During sliding the approximation can constrain the kinetic coefficient, provided force and relative velocity are measured and competing contacts are accounted for. A compliant contact further introduces internal deformation state. For a spherical indenter on an ideal elastic half-space, Hertz theory gives $f_n=(4/3)E^*\sqrt{R}\,\delta^{3/2}$. The effective modulus $E^*$ cannot be identified from force alone without information about radius $R$, indentation $\delta$, and boundary conditions. Viscoelastic, adhesive, anisotropic and large-deformation contacts depart from this approximation. Consequently a model trained on arbitrary indentation images can confuse geometry, force and material identity even if its classification accuracy is high in a narrow dataset. Such ambiguities are an important motivation for interactive rather than static perception.

A grasp with multiple contacts has a net object wrench $w=G(q,c)f$, where $G$ is the grasp map determined by contact positions and orientations. Multiple contact-force distributions may produce the same wrench. Joint torque measurements and wrist force sensors therefore complement rather than replace distributed tactile measurements. Conversely a local tactile array alone may not reveal external forces acting on an object outside its sensing region. The scientific challenge is to infer a sufficient interaction state by combining heterogeneous evidence and modeling the null spaces of each measurement. The classic survey of tactile sensing in dexterous hands by \citet{Kappassov2015} provides a useful bridge between sensor integration and these manipulation requirements.

\section{Tactile sensing as a task-dependent design problem}
The diversity of flexible and magnetic sensing technologies is documented in \citet{Liu2023,Man2022}; normal and shear force decoupling poses distinct measurement challenges \citep{HuangShear2024}. Optical morphology and packaging are addressed by TacTip and modular GelSight designs \citep{Ward2018,Agarwal2025}. Finite-element-based force supervision \citep{Sferrazza2019} illustrates the importance of independent physical calibration rather than relying solely on image similarity.

\subsection{Measurement modalities}
Flexible electronic skins provide a complementary route to optical fingertip sensing. \citet{Yogeswaran2015} reviewed materials and fabrication approaches for distributed electronic skin, motivating the joint selection of transduction, substrate compliance and integration technology. For embodied learning, these engineering choices determine the available contact evidence; they cannot be treated solely as interchangeable input formats.

Robotic touch spans optical, capacitive, resistive, magnetic, piezoelectric, acoustic and hybrid transduction. The relevant design space includes spatial and temporal resolution, dynamic range, sensitivity, normal and shear response, mechanical compliance, footprint, calibration burden, durability and data throughput. Historical reviews document the diversity of robotic skins \citep{Dahiya2010}. Optical sensors are particularly attractive for detailed contact geometry and image-based pretraining; however, camera packaging, elastomer response, imaging rates and illumination can constrain certain deployments. These constraints depend on the implementation and should not be attributed uniformly to all optical devices.

Electrical taxel arrays can offer distributed sensing with compact electronics. Magnetic skins can infer multidirectional deformation, but field interference and calibration require attention. Piezoelectric elements are useful for transient contact and vibration; static force estimation generally requires another mechanism. Wrist force/torque sensing supplies resultant wrench information without uniquely localizing individual contacts. Hybrid systems can combine modalities when their observability and timing requirements differ.
\begin{table}[htbp]\centering\small\caption{Qualitative sensor selection guide. Capabilities are implementation-dependent, not measured rankings.}
\begin{tabularx}{\linewidth}{p{29mm}YY}\toprule Technology & Useful evidence and applications & Design considerations\\\midrule
Optical elastomer & Local geometry, deformation, texture; precision manipulation & Optical package, frame rate, elastomer wear, force calibration\\
Capacitive array & Distributed pressure and proximity in some designs; skins & Cross-talk, drift, shielding, wiring\\
Piezoresistive & Pressure and strain; flexible coverage & Hysteresis, nonlinear response, repeatability\\
Magnetic & Local multidirectional deformation; compact fingertips & Field interference, calibration and mechanical coupling\\
Piezoelectric/ acoustic & Transients, slip and vibration & Static response limitations, filtering and noise\\
Force/torque & Net wrench; assembly and compliant control & No unique local pressure distribution\\
Hybrid skin & Complementary static and dynamic evidence & Synchronization, calibration and integration\\\bottomrule
\end{tabularx}\end{table}
\subsection{Co-design with learning and control}
Sensor choice should start with the latent variables and action deadlines of a task. Geometry-sensitive insertion may benefit from contact shape; fragile grasping may require accurate normal force and slip cues; whole-body manipulation requires coverage and localization. A high-dimensional tactile image is not inherently more informative than a calibrated force vector for every decision. Conversely, reducing touch to scalar pressure may discard critical shear and spatial structure.

We propose comparing sensors on information gained per interaction, uncertainty in estimated physical quantities, task success with identical experimental constraints, and end-to-end delay. These metrics complement conventional specifications and avoid ranking devices without considering the task. ReSkin and AnySkin illustrate replaceable skin designs, while distributed sensing such as uSkin supports contact across multiple hand locations \citep{Bhirangi2021,Bhirangi2025,Guzey2023}. No single interface resolves all sensing and embodiment requirements.
\subsection{Sensor placement and the limits of optical interfaces}
Optical force estimation depends on elastomer properties, illumination, contact geometry and calibration \citep{Fang2025}. A high-resolution deformation image is not automatically a calibrated force field. Resistive sensing \citep{ZhuSensor2022} offers different packaging and measurement trade-offs. For distributed hands, the routing, attachment, replacement and coverage of the sensing surface can dominate nominal resolution. A hybrid architecture could combine sparse high-resolution fingertip sensing with lower-resolution distributed contact arrays and joint torque sensing. Its merits should be tested under matched total cost, latency, contact coverage and mechanical constraints rather than assumed. A camera-based sensor can be optimal for local shape reconstruction while a thin array can be preferable for contact localization across a palm. The distinction depends on the specific implementation, not merely the transduction label.
\begin{table}[htbp]\centering\small\caption{Task-conditioned sensing requirements; proposed design criteria, not measured rankings.}\begin{tabularx}{\linewidth}{p{32mm}YY}\toprule Task & Required evidence & Design risk\\\midrule Texture identification & Dynamic surface response and controlled sliding & Load and speed confounding\\ Precision insertion & Local alignment, contact transition and wrench & Occlusion and delayed corrections\\ Fragile grasp & Load distribution and incipient slip & Damage from excessive force\\ In-hand rotation & Multi-contact geometry and shear & Unobserved contact transitions\\ Whole-body contact & Broad coverage and localization & Wiring, calibration and repair\\\bottomrule\end{tabularx}\end{table}

\subsection{Distributed tactile morphology}
An early example of distributed physical inference is \citet{KaboliHum2014}, who used arm-mounted multimodal skin on a humanoid to discriminate texture, weight and compliance through sliding and holding interactions. Acceleration and force measurements served different physical inference objectives, illustrating why distributed sensing and exploratory actions must be designed together.

\citet{Mittendorfer2015} demonstrates whole-body tactile interaction using modular artificial skin on a humanoid. Distributed sensing introduces a calibration and correspondence problem: each contact observation must be related to its position on an articulated body. Unlike fingertip-only sensing, the agent may need to infer simultaneous contacts on multiple links and distinguish intentional support from unexpected collision. A suitable representation should combine taxel geometry, link pose, timestamps and measurement uncertainty; a fixed image grid need not preserve the relevant topology. Evaluate coverage and localization jointly with wiring burden, replacement and communication latency.

A hand combining fingertip cameras with a palm array can observe local deformation and previously unobserved palm contacts. Test recovery from obscured contacts against vision and proprioception baselines, distinguishing missing measurements from biased measurements.

\subsection{Whole-body sensing as a distributed estimation problem}
\citet{KaboliTouch2015} investigated recognition of touch modalities using multimodal skin distributed across the upper body of a humanoid. This complements local fingertip perception by emphasizing the interpretation of contact events over a larger embodied surface. Such recognition is a prerequisite for, but does not by itself establish, safe whole-body interaction control.

Large-area tactile systems introduce architectural requirements that are largely absent from fingertip-only sensing. The early capacitive modular skin of \citet{Cannata2008} illustrates a networked approach in which local pressure measurements are transmitted from mechanically conformable modules. The design supports a trade-off between spatial resolution and response time. Together with the whole-body integration investigated by \citet{Mittendorfer2015}, this work suggests that a tactile interface should be understood as a collection of spatially registered measurement processes rather than a single image encoder. Each module has a local coordinate frame, calibration, response delay and confidence. Changes in robot posture transform these local observations into a common body or world frame.

For contact region $i$, let $r_i(q)$ denote its location in the robot frame, $J_i(q)$ its Jacobian, and $f_i$ the estimated local wrench. A contact-aware controller can use the approximate generalized contact load $\tau_c=\sum_i J_i(q)^\top f_i$. This expression assumes consistent wrench coordinates and neglects unmeasured contacts; it is not an assertion that the skin directly measures all six wrench components. With incomplete force observability, the controller should propagate uncertainty and use independent joint torque or force measurements when possible. Distinguishing intended support contacts from unexpected collisions requires task intent, temporal context and geometric constraints, not only a threshold on tactile magnitude.

Distributed sensing also changes the learning problem. The number of active contact sites varies over time, and taxel availability changes after maintenance. A graph or set representation can attach measurements to surface coordinates, local normals and uncertainty, while maintaining a separate fast event path for safety-critical contacts. Missing observations should be masked rather than replaced by zeros that may be misinterpreted as confirmed absence of contact. Benchmarks should explicitly test changes in skin coverage and module replacement, as well as shifts in hand geometry. A learned whole-body model must not be the sole protective function; independently validated safeguards remain necessary.

\section{Active, interactive and predictive perception}
Action-conditioned slip forecasting \citep{Mandil2022} and proactive trajectory modulation \citep{Nazari2023,Nazari2025} exemplify the distinction between recognizing an undesirable contact event and changing the future interaction to prevent it. These complement epistemic exploration: an action may be chosen either to reduce uncertainty or to avoid a predicted failure, and sometimes to achieve both.

\subsection{From observation to deliberate experimentation}
ViTract \citep{DuttaViTract2024} addresses object shape perception through active visuo-tactile interaction. The approach is relevant to the distinction between recognizing an object from an existing observation and obtaining new physical evidence to refine its geometric description. Geometry acquisition is an intermediate capability, rather than a demonstration of general-purpose manipulation.

Active perception selects sensing actions; interactive perception deliberately changes the physical state to reveal information; predictive perception anticipates sensory or physical outcomes. They overlap but are not interchangeable. An active camera movement may not change an object; pushing an object changes its state and reveals dynamics; predicting its motion can guide the next push. Touch commonly combines all three.

Early tactile learning demonstrates the importance of action-conditioned evidence. \citet{Kaboli2017} studied active object learning with multimodal robotic skin; \citet{Kaboli2018} investigated tactile texture descriptors; \citet{Feng2018} explored transfer of prior tactile knowledge using pressing, sliding and static contact. \citet{Kaboli2019} extended the problem toward active discrimination and object search in unknown workspaces. These studies establish a connection between exploratory behavior and reusable representations that is directly relevant to current model pretraining.
\subsection{Information-aware action selection}
The relative merits of information gain criteria depend on the estimation problem and acquisition budget. \citet{MuraliIG2022} compared several criteria within a translation-invariant quaternion filtering approach to pose estimation and reported similar pose accuracy with sparse measurements. The result motivates assessing the computational cost and robustness of exploration objectives alongside accuracy.

A robot can choose an exploratory action by maximizing expected information gain about a property $\eta$:
\begin{equation}
I_b(\eta;y'\mid a)=\E_{y'\mid b,a}\left[D_{\mathrm{KL}}\big(p(\eta\mid h_t,a,y')\Vert p(\eta\mid h_t)\big)\right].
\end{equation}
Information gain alone may reward irrelevant or unsafe probes. Incorporate task reward and interaction cost within a safe action set:
\begin{equation}
a^*=\arg\max_{a\in\mathcal A_{\rm safe}}\left[\E(R_{\rm task})+\lambda I_b(\eta;y'\mid a)-\mu C(a)\right].
\end{equation}
Terminate exploration when its expected decision benefit no longer justifies its cost; a controlled lift may resolve mass uncertainty, but may be inappropriate for fragile objects.

Transferring visual experience to touch also predates current multimodal foundation models. xAVTNet \citep{MuraliCross2022} uses labeled visual point clouds and unsupervised cross-modal adaptation to recognize previously untouched objects with active tactile acquisition on a different robot. The experiment provides evidence of recognition transfer across sensing modalities and platforms, but does not establish zero-shot transfer of manipulation policies.

Active transfer learning \citep{KaboliTransfer2018} addresses a related question to modern tactile pretraining: how experience with earlier objects can inform discrimination of unfamiliar objects in unstructured environments. Transfer of a representation and transfer of an exploration policy must nevertheless be tested separately. The former can reduce the amount of target supervision; the latter can reduce the number or cost of physical probes. A benchmark can compare fixed exploration, learned exploration and transfer-enhanced exploration are compared at equal physical interaction budgets. Active pushing \citep{DuttaPush2023} and category-level reconstruction of transparent objects \citep{MuraliTransparent2023} further illustrate that deliberate physical intervention can reveal information unavailable to visual observation alone. The findings support explicit intervention variables in world models rather than relying exclusively on passive cross-modal alignment.

\subsection{Interactive visuo-tactile inference}
\citet{MuraliShared2025} extend interactive pose inference to a two-robot system that shares a visuo-tactile scene representation, declutters the workspace and estimates the six-degree-of-freedom pose and three-dimensional scale of an unfamiliar target. This shows how actions and observations may be distributed across embodiments. It also exposes a requirement for shared spatial registration and consistent uncertainty estimates, beyond simply sharing learned features.

Visual geometry provides context for choosing contact locations; tactile observations reduce uncertainty where vision is occluded or local geometry is ambiguous. \citet{Murali2022} investigated active visuo-tactile pose estimation in dense clutter. \citet{Dutta2025} coupled predictive interaction models and filtering with multi-step information gain to infer persistent properties using pushing and pulling. These methods illustrate why physical inference cannot be reduced to matching image embeddings: actions and temporal consequences supply evidence about latent quantities.

Evaluate hidden-state estimates against independent property measurements and forecasts against subsequent trajectories; neither guarantees improved manipulation.
\subsection{Exploration policies and evaluation}

Bayesian texture exploration by \citet{Fishel2012} uses exploratory movements to select informative tactile evidence. \citet{Martinez2017} integrates Bayesian inference with sensorimotor exploration of unknown shapes, while \citet{Martinez2020} combines sensory forecasts with observations to adapt exploration. Both approaches address epistemic planning with learned world models. Comparisons must hold the allowed contact force, travel distance and observation budget constant; classification accuracy alone does not establish that the selected actions are efficient. The distinction between information acquisition and task execution is especially important when probing changes the object itself.

\citet{DuttaCross2024} combined visual shape information with a learned mass prior, then refined physical estimates through non-prehensile pushing and dual filtering. Newly inferred properties update the cross-modal predictor using a surprise-based criterion. This connects prior learning with active identification and continual refinement, while requiring evaluation on objects whose geometry and mass are not correlated as in training.

Transfer of exploratory behavior must be assessed separately from transfer of recognition features \citep{Feng2018}, using independent pose and material measurements.

Action-conditioned filtering estimates the current hidden state \citep{DuttaFilter2025}; predictive inference selects future interactions \citep{Dutta2025}. A mean sensory forecast alone cannot quantify uncertainty about persistent mechanical properties.

\subsection{Exploratory motion as a physical identification experiment}
The choice of motion determines the parameters that can be identified. Center-of-mass exploration is an illustrative case: \citet{YaoCOM2017} study tactile-based exploration and discrimination of object mass distribution. A controlled change of orientation alters gravitational moments while leaving other properties approximately constant, enabling discrimination of hypotheses that are ambiguous under a fixed grasp. Similarly, \citet{MuraliReg2021} investigate active visuo-tactile registration in an unknown workspace. The contact geometry acquired through motion supplements visual registration; the value of the next touch depends on the current geometric uncertainty rather than only the novelty of the tactile reading.

An experiment design perspective clarifies the difference between learning a classifier and learning how to collect evidence. Let $\eta$ be a vector of unknown physical parameters and $h(a,\eta)$ the predicted observation under an exploratory action. For locally Gaussian measurement noise with covariance $R$, the information matrix of a sequence of independent observations can be approximated as $\mathcal I=\sum_k H_k^\top R_k^{-1}H_k$, with $H_k=\partial h(a_k,\eta)/\partial\eta$. Singular or poorly conditioned directions indicate parameter combinations that are difficult to identify. Maximizing a regularized log determinant of this matrix is one possible experiment design objective, subject to physical limits and task costs. The approximation breaks down around discontinuous contact transitions, where a multimodal belief and explicit mode hypotheses may be more appropriate.

Record commanded and realized motion, contact history and sensor configuration in pretraining episodes so that intervention prediction can be evaluated outside the training behavior distribution.

\section{Representation learning for physical interaction}
Earlier visuo-tactile self-supervision \citep{Lee2018} provides context for masked multimodal learning \citep{Sferrazza2023}. Cross-sensor contrastive objectives \citep{Rodriguez2025}, multisensory touch beyond optical pixels \citep{Higuera2025}, and force-based canonical representations \citep{Wu2025a} suggest different routes to abstraction. Their transfer claims should be separated according to whether the target differs in calibration, morphology, or transduction principle.

\subsection{Task-relevant tactile representations}
A representation $z_t=f_\theta(h_t,e,\psi)$ must preserve the evidence required by its downstream task. Pressure variation can be a nuisance for texture recognition yet essential for grasp stability.

Reconstruction, contrastive learning, masked modeling and predictive learning provide different inductive biases. A reconstruction objective may preserve sensor appearance; contrastive alignment defines equivalence through positive pairs; masked modeling encourages contextual inference; action-conditioned prediction encourages retention of variables that explain transitions. Sparsh compares self-supervised tactile objectives, and UniT studies data-efficient transferable representations \citep{Higuera2024,Xu2025b}. Their results should be interpreted within the specific sensors and downstream evaluation protocols used.
\subsection{Multimodal fusion and physical alignment}
Robust geometric alignment is an important enabling component of physically grounded multimodal representations. GMCR \citep{GentnerGMCR2023} formulates point cloud registration through graph-based maximum consensus estimation. Its relevance here is the registration of heterogeneous spatial evidence; it is not itself a tactile foundation model.

Fusion may use geometric correspondence, cross-attention, probabilistic estimation or phase-dependent gating. 3D-ViTac \citep{Huang2024a} illustrates spatial alignment for contact localization; UniTouch \citep{Yang2024} aligns modalities semantically, which need not preserve quantitative loading or deformation.

A proposed training objective combines prediction, physical supervision, cross-modal alignment and calibrated uncertainty:
\begin{equation}
\mathcal L=\lambda_p\mathcal L_{\rm pred}+\lambda_f\mathcal L_{\rm phys}+\lambda_a\mathcal L_{\rm align}+\lambda_u\mathcal L_{\rm uncertainty}.
\end{equation}
Ablations can isolate each loss; physical supervision must account for measurement uncertainty and unavailable labels.
\subsection{Comparative representation evidence}
Masked autoencoding \citep{Cao2023} and self-distillation \citep{Grill2020} optimize different invariances. ImageBind \citep{Girdhar2023} motivates semantic alignment, while VITaL \citep{George2024} motivates transfer even when touch is absent at deployment. AnyTouch and its successor focus on static and dynamic optical observations \citep{Feng2025,Feng2026}. Calibration-conditioned representations \citep{Gupta2025} instead explicitly account for sensor variation. Force-centered transfer \citep{ChenForce2026,ChenTransfer2026} aims to retain a physically meaningful quantity across hardware. These methods should not be conflated: transfer between optical devices is a narrower claim than transfer between optical, magnetic and resistive devices with different observability.
\begin{table}[htbp]\centering\small\caption{Representative representation strategies and decisive follow-up tests. The studies use different experimental protocols; the proposed tests are not reported comparative results.}\begin{tabularx}{\linewidth}{p{32mm}YY}\toprule Method & Learning signal & Decisive test\\\midrule TacMAE \citep{Cao2023} & Masked reconstruction & Hold out sensor and contact regime\\ AnyTouch \citep{Feng2025} & Cross-sensor dynamic correspondence & Hold out transduction type\\ UniForce \citep{ChenForce2026} & Force-aligned latent & Calibrated force and slip errors\\ VITaL \citep{George2024} & Vision--touch alignment & Train-time versus test-time touch\\ SITR \citep{Gupta2025} & Calibration conditioning & New sensor with bounded calibration\\\bottomrule\end{tabularx}\end{table}

\subsection{Data structures and action-conditioned filtering}
\citet{Albini2025} reviews tactile data representation as a design decision linking hardware, information and downstream computation. This complements learned encoders: a spatial array, contact graph or asynchronous event stream imposes a different inductive bias before learning begins. \citet{DuttaFilter2025} studies an action-conditioned latent filter for continuous surface-property inference, offering a contrast to discrete texture classification. A structured latent state can support interpolation and uncertainty-aware decisions, but its physical interpretation should be tested using independent measurements and interventions that vary contact load and sliding velocity.

\subsection{Physical information retained by self-supervised objectives}
Masked autoencoding predicts omitted measurement components \citep{Cao2023,He2022}. If the omitted region is recoverable from local appearance, the representation may reconstruct texture without representing the forces that produced it. Contrastive objectives assign similarity according to the definition of positive pairs: paired readings from different sensors can encourage invariance to hardware, while synchronized vision and touch can encourage semantic correspondence. A cross-sensor positive pair is physically meaningful only when the relevant interaction variables match. Aligning signals from dissimilar loading histories may collapse distinctions that a controller needs. Self-distillation and latent prediction remove some reconstruction demands but retain the same issue of specifying physically appropriate invariances.

\citet{Heng2025} investigate cross-modal representations for visuo-tactile dexterity; Tac-DINO \citep{LiTacDINO2026} aligns localized tactile evidence with visual patches rather than an entire scene. The spatial granularity of pairing is therefore an explicit design variable. A patch-level objective may reduce unrelated visual context, but the corresponding patch must be geometrically and temporally registered. Predictive force attention \citep{LiAttention2025} and joint masked representation learning \citep{Sferrazza2023} illustrate alternatives to fixed feature concatenation. Their utility should be tested under modality dropout, occlusion and altered contact dynamics. A representation may excel at semantic retrieval while losing sensitivity to slip; conversely a force-sensitive representation may be unsuitable for texture recognition. A shared physical latent space is not automatically a universal sufficient statistic.

\begin{table}[htbp]\centering\small\caption{Representative representation methods and the scientific assumptions that should be tested.}
\begin{tabularx}{\linewidth}{p{29mm}YY}\toprule Method & Intended structure & Key evaluation question\\\midrule
TacMAE \citep{Cao2023} & Masked tactile reconstruction & Does reconstruction retain mechanics beyond appearance?\\
T-DEX \citep{Guzey2023} & Self-supervision from robotic play & Which exploratory behaviors support transfer?\\
Sparsh \citep{Higuera2024} & Comparative self-supervised optical pretraining & Are tactile probes predictive of control success?\\
T3 \citep{Zhao2024} & Shared features across sensors & Is transfer retained on unseen transduction families?\\
UniForce \citep{ChenForce2026} & Force-aligned latent space & Which local contact variables are lost by alignment?\\
Tac-DINO \citep{LiTacDINO2026} & Spatially localized cross-modal pairing & How sensitive is alignment to pose and timing error?\\\bottomrule
\end{tabularx}\end{table}

\subsection{Evidence from representation and policy experiments}
A representation benchmark and a manipulation experiment test different claims. T-DEX \citep{Guzey2023} uses 2.5 hours of exploratory data and evaluates a nonparametric visuo-tactile policy on five dexterous tasks. The authors report a mean 1.7-fold performance improvement relative to vision- and torque-based alternatives. This establishes utility under the reported embodiment and task suite, not a universal advantage of touch. Sparsh \citep{Higuera2024} uses over 460,000 optical tactile images and reports a 95.1\% average relative improvement across six TacBench tasks against task-specific end-to-end training. The endpoint is a heterogeneous benchmark aggregate, not a manipulation success rate. T3 \citep{Zhao2024} aggregates over three million observations spanning 13 sensors and 11 tasks and demonstrates benefits of pretraining for electronics insertion. These results should motivate matched comparisons of representation quality, transfer cost and closed-loop success, rather than a single ranking by reported percentage.
\citet{Higuera2025} extends the input space to pressure, motion and audio in addition to optical deformation. The reported 63\% relative policy-success improvement over an image-only end-to-end comparison provides a reason to investigate complementary physical channels. It does not isolate the effect of each channel from the effect of pretraining. A factorial experiment should separately vary modalities, pretraining, architecture and downstream experience. UniTouch \citep{Yang2024} instead uses alignment to a pretrained image embedding to transfer multimodal semantics; success at grasp prediction or question answering does not necessarily establish sufficient mechanical information for force control.
\begin{table}[htbp]\centering\small\caption{Selected author-reported representation results, checked against publisher abstracts. Relative gains are not percentage-point gains; metrics and protocols are not harmonized.}\begin{tabularx}{\linewidth}{p{24mm}YY}\toprule Study & Reported evidence & Interpretation limit\\\midrule
T-DEX & 2.5 h play; five tasks; 1.7-fold average performance & Specific hand and policy baselines\\
Sparsh & 460,000+ images; six tasks; 95.1\% average relative gain & Benchmark aggregate, not task success\\
T3 & 3M+ points; 13 sensors; 11 tasks; insertion gains of 25\% vs scratch and 53\% vs no touch & Optical sensor family and selected insertion protocol\\
TacX & 1M interactions; 63\% relative policy-success gain vs image-only end-to-end baseline & Modality and pretraining effects not independently isolated\\\bottomrule\end{tabularx}\end{table}

\section{Embodied robot learning and policy design}
Imitation learning objectives \citep{Osa2018} should be distinguished from temporal policy architectures such as action chunking \citep{ZhaoACT2023}. Force-domain diffusion \citep{Wu2025b} further illustrates that the generated variable need not be a position trajectory. This difference is important when matching policy outputs to physical feedback loops.

\subsection{Learning objectives versus model architectures}
Imitation learning estimates actions from demonstrations. Reinforcement learning optimizes expected return through interaction. Self-supervision learns from the structure of observations and transitions. Diffusion and flow matching describe generative distributions and can be used within several learning paradigms. These are orthogonal axes rather than competing mutually exclusive categories.

Tactile imitation learning can acquire contact-rich skills efficiently when demonstrations include diverse contacts and recovery behaviors. However, a policy trained solely on successful demonstrations may encounter unfamiliar contacts at deployment. T-DEX uses pretrained representations and robotic play \citep{Guzey2023}; exUMI uses action-aware tactile pretraining \citep{Xu2025a}. Their relevance is not that one architecture is universally preferable, but that learning from unlabelled interactions can complement costly task demonstrations.

Reinforcement learning can discover corrective behaviors beyond recorded demonstrations, but physical exploration has costs. Simulated privileged information can support training, provided the deployed policy receives only available observations. ReSkin-based in-hand translation illustrates the use of simplified normal and shear evidence for transfer \citep{Yin2025a}. Safety constraints and realistic contact uncertainty must be built into exploration rather than evaluated only after training.
\subsection{Generative policies and contact timing}
A generative policy models $p(a_{t:t+H-1}\mid h_t,g)$, where $g$ is a goal. Diffusion policies can represent multiple plausible action sequences \citep{Chi2025}, but generating a trajectory does not itself predict its physical consequences. Moreover, action chunks introduce delays between observations and decisions. Reactive Diffusion Policy demonstrates a slow-fast division between generative behavior and tactile refinement \citep{Xue2025}. An effective architecture must specify the feedback path, action interruption conditions and latency budget.
\begin{table}[htbp]\centering\small\caption{Orthogonal dimensions for classifying tactile robot learning systems.}
\begin{tabularx}{\linewidth}{p{32mm}YY}\toprule Dimension & Example alternatives & Key evaluation question\\\midrule
Information acquisition & Passive, exploratory, task-driven, active & Is the observation informative by design?\\
Learning objective & Supervised, self-supervised, imitation, RL & What signal drives improvement?\\
Representation & Features, tokens, fields, beliefs & Which physical variables survive compression?\\
Policy family & Regression, autoregression, diffusion, flow & How are feasible actions generated?\\
Dynamics model & None, analytic, latent, hybrid & Can alternatives be evaluated before execution?\\
Control & Open-loop chunks, servoing, MPC, impedance & How are disturbances and constraints handled?\\
Transfer & Object, task, sensor, embodiment & What changes and what adaptation is allowed?\\\bottomrule\end{tabularx}\end{table}
\subsection{Reward design and corrective experience}
Tactile reinforcement learning can use physical signals as observations, reward components or safety constraints; these roles should be distinguished. SAC-based peg insertion \citep{Tang2025} and language-assisted reward design for in-hand manipulation \citep{Field2025} illustrate different routes to policy improvement. A force penalty alone may induce contact avoidance, while a success reward may permit excessive loading. Define constraints separately from preferences and evaluate violations even on successful trials. Demonstration data should include near-failure and recovery episodes, because successful trajectories alone do not identify corrective actions for contacts outside the training support. Portable gripper data \citep{ZhuWild2026} offer one avenue for increasing interaction diversity but require auditing action correspondence and sensor calibration at deployment.

\subsection{Learning from interaction distributions and corrective data}
Behavior cloning approximates an expert action distribution conditional on recorded observations. Contact errors may push the robot outside that distribution, at which point a tactile encoder can correctly identify a failure without the policy knowing how to recover. Corrective demonstrations, simulated perturbations, and targeted physical exploration can expand the support of the training distribution. Compare the number of successful nominal demonstrations with the number and diversity of recovery examples. Reinforcement learning can discover corrective actions, but rewards must distinguish task progress from unsafe forces; maximizing success alone can encourage damaging strategies. Text2Touch \citep{Field2025} illustrates reward generation for dexterous interaction, while the visuo-tactile reinforcement-learning setting of \citet{Tang2025} addresses insertion. Reward design should be audited on adversarial edge cases, not merely average simulated return.

Action chunking and diffusion \citep{ZhaoACT2023,Chi2025} represent temporal coherence in demonstrations. Their risk in contact-rich settings is execution of an outdated plan after an unanticipated contact. FoAR \citep{HeFoAR2025} introduces force-aware reactive behavior; Reactive Diffusion Policy \citep{Xue2025} separates nominal action generation from higher-frequency refinement. These models motivate a variable execution horizon: in free motion an action chunk may be executed longer, while unexpected contact should trigger reassessment. For meaningful comparison report the inference period, action period, measured sensing-to-actuation delay and controller bandwidth separately. Test whether gains come from faster feedback or a more expressive nominal policy by holding one component fixed while changing the other.

\section{Grasping and contact-rich manipulation}
Learning to grasp without vision \citep{Murali2020}, pose-and-shear tactile servoing \citep{Lloyd2024}, and extrinsic contact-mode control \citep{Oller2024} highlight complementary capabilities. Compliant insertion \citep{Azulay2025}, garment unfolding \citep{ZhangDemiris2023}, and simulation-refined bimanual assembly \citep{HuangRefine2025} further show why a single grasp-success benchmark cannot characterize the breadth of tactile manipulation.

\subsection{Grasp formation, stability and adaptation}
Grasping involves selecting contact locations, forming contacts, regulating forces and adapting as the object moves. Vision can propose geometric grasps, but actual stability depends on friction, load, contact geometry and disturbances. Tactile feedback enables correction after contact and can support estimation of hidden mechanical variables. Under ideal Coulomb friction, a contact with normal force $f_n$ and tangential force $f_\tau$ must satisfy $\|f_\tau\|\leq \mu f_n$ to remain sticking. A controller should not simply maximize normal force because damage thresholds and actuator constraints impose upper limits.

LeTac-MPC illustrates learned tactile state and predictive grasp control \citep{XuShe2024}. Tests of grasp stability should vary mass, friction, compliance and center of mass independently and record damage, slip and recovery as well as successful lifts.
\subsection{Dexterous, bimanual and non-prehensile manipulation}
In-hand recognition through small fingertip sliding movements was demonstrated by \citet{KaboliInHand2015}, who combined artificial skin and tactile descriptors with supervised and online learning. This highlights the importance of exploratory motion even after grasp establishment: the information content of touch depends on relative motion between the surface and sensor.

\citet{KaboliReuse2016} investigated reuse of tactile experience for in-hand discrimination, establishing a connection between prior physical experience and efficient acquisition of new tactile skills. Transfer of texture recognition is a narrower goal than transferable dexterity, but provides an informative precursor for modern pretrained representations.

In-hand manipulation requires contact transitions and coordinated control of multiple fingers. Tactile coverage, contact assignment and temporal synchronization become critical. Local sensing cannot always resolve global object pose; proprioception and external vision can complement it. A contact-aware world model must predict contact formation and loss rather than assuming a fixed contact graph.

Bimanual manipulation introduces inter-arm constraints and shared loads. Non-prehensile pushing and tool use rely on contacts with the environment that may be only partially sensed. Models should represent object-environment as well as robot-object contact. Physically structured optimization for tool manipulation and learned tactile dynamics for pushing exemplify this broader interaction space \citep{Shirai2023,Oller2023}. Shared representations across contacts are promising but require explicit tests of correspondence and transfer.
\subsection{Assembly, deformable objects and whole-body interaction}
Insertion requires detection of misalignment, jamming and contact transitions. Force-sensitive correction can be more important than semantic recognition after approach. Comparisons across insertion systems are confounded by differences in geometric tolerances, initial pose errors, force limits and cycle time. Deformable object manipulation requires state representations that account for distributed deformation and history, rather than only rigid pose. Whole-body interaction extends sensing to arms, torso and other surfaces, where coverage, safety and distributed processing dominate different parts of the design space.
\begin{table}[htbp]\centering\small\caption{Task-oriented design hypotheses, to be tested under controlled conditions.}
\begin{tabularx}{\linewidth}{p{27mm}YYY}\toprule Task & Required evidence & Candidate sensing & Evaluation beyond success\\\midrule
Stable grasp & Loading, slip, contact distribution & Shear/normal skin, optical, wrench & Slip, peak force, damage\\
Insertion & Alignment, jam, force transition & Optical geometry, wrench, taxels & Tolerance, cycle time, force\\
In-hand rotation & Contact motion, local pose & Distributed fingertips and skin & Pose error, dropped objects\\
Deformable handling & Strain, local geometry, tension & Optical, distributed pressure, vision & Deformation, tears, recovery\\
Whole-body contact & Location, load and coverage & Distributed skin, proximity, wrench & Contact safety, coverage, latency\\\bottomrule\end{tabularx}\end{table}
\subsection{Extrinsic dexterity and contact topology}
TEXterity \citep{Bronars2024} exemplifies the use of environmental contacts in manipulation. The observation model must therefore account for contacts not directly instrumented by the robot. Whole-arm reactive sensing \citep{Caroleo2024} highlights the complementary need to detect and regulate unintended contacts. One possible representation is a time-varying graph whose vertices are rigid or deformable bodies and whose edges represent contact hypotheses with uncertainty, normal direction and load. Graph topology changes during rolling, sliding, lifting and regrasping. A graph-based predictor should be compared with a history-conditioned baseline on unseen contact sequences and not only on trajectories with fixed contact modes.

\citet{Calandra2018} trains an action-conditioned visuo-tactile grasp-adjustment model using approximately 6450 trials with optical fingertips. The model evaluates candidate adjustments rather than merely classifying the present grasp. In contrast, \citet{Veiga2018} uses BioTac measurements to forecast slip and regulate grip force on previously unseen objects. These examples show that predictive manipulation predates current foundation models and that different transduction mechanisms can support useful predictive control. Their endpoints differ: regrasp selection and slip stabilization are not interchangeable measures of dexterity. Future comparisons should report object-level holdouts, peak forces, recovery latency and success under controlled disturbances.

\subsection{Task-specific evaluation of contact-rich manipulation}
A successful lift can conceal excessive grip force or latent instability; in-hand repositioning instead requires controlled contact transitions.

For insertion and assembly, contact patterns constrain the pose error and reveal whether alignment, jamming or excessive loading is occurring. The solution may require reducing force rather than increasing it. Force-domain diffusion \citep{Wu2025b}, structured contact optimization \citep{Oller2024}, and visuo-tactile insertion \citep{Azulay2025} illustrate complementary control designs. Evaluate tolerances, contact force maxima, recovery after misalignment and completion time, with the same fixtures and initial pose distribution. For articulated objects, Tac-Man \citep{ZhaoTacMan2025} demonstrates a tactile-guided strategy without a prescribed kinematic model; the generalization question is whether novel articulation types and force limits are covered, not merely whether novel handles are used.

Deformable objects introduce distributed state and history dependence; two visually similar configurations may have different internal tension or folding states. Garment manipulation \citep{ZhangDemiris2023} and tactile-informed dynamics for dense packing \citep{Ai2024} motivate models of geometry and material response rather than rigid-object pose alone. SoftVTBench \citep{JingSoft2026} is a recent preprint resource focused on deformation-aware evaluation. A task benchmark should report damage, strain, contact loss and final shape alongside nominal completion. For bimanual manipulation, the actions of both arms must be synchronized, and the effect of one arm's movement on the other arm's contact forces must be represented. For whole-body interaction, contact may be intentional on non-end-effector links; a collision avoidance system cannot treat every contact as equally undesirable. Distributed skin \citep{Mittendorfer2015} and tactile-reactive movement in clutter \citep{Caroleo2024} support a broader view of manipulation beyond fingertips.
\begin{table}[htbp]\centering\small\caption{Task-specific evidence requirements for manipulation studies.}
\begin{tabularx}{\linewidth}{p{32mm}YY}\toprule Task family & Mechanisms to compare & Outcomes beyond completion\\\midrule
Grasp and lift & Force regulation, slip forecasting, regrasp & Load margin, object damage, disturbance recovery\\
In-hand manipulation & Contact switching, shear inference, proprioception & Pose error, dropped objects, contact stability\\
Assembly & Local geometry, wrench, compliance, search & Peak force, jamming, insertion time\\
Deformable objects & Shape and tension inference, bimanual coordination & Strain, final shape, irreversible deformation\\
Articulated objects & Constraint inference and adaptive exploration & Unseen mechanisms, force limits, recovery\\
Whole-body contact & Distributed sensing and link-level control & Contact localization, unintended force, safe progress\\\bottomrule
\end{tabularx}\end{table}

\subsection{Deformable manipulation: local evidence and global shape}
Deformable manipulation is not a single task family. A cable is approximately a one-dimensional elastic body with bending and twisting modes; a cloth is a two-dimensional sheet with folding, self-contact and anisotropic stretch; a filled flexible container has coupled internal mass motion and surface deformation. A tactile imprint is a local boundary observation and cannot, by itself, reconstruct the complete configuration of any of these systems. A useful controller therefore needs a global representation of task progress and a local representation of contact quality. The appropriate state abstraction may be a cable tangent, a cloth edge, a layer count or an estimated center of mass rather than a full mesh.

\citet{KaboliDeform2017} combine tangential-force slip detection with weight-dependent grasp regulation for objects whose mass distribution changes during handling. Their work motivates treating load and deformation as simultaneous constraints rather than maximizing grip force. \citet{SheCable2021} estimate local cable orientation and sliding friction using GelSight and couple separate gripping and alignment controllers; their system follows a randomly configured one-meter cable using two to three regrasps. \citet{Tirumala2022} use magnetic ReSkin measurements to identify cloth layers and select grasp locations; 180 physical trials support the value of tactile information compared with non-tactile baselines. \citet{Sunil2023} combine edge classification and local tactile pose control with a visual grasp affordance, reporting 90\% success for grasping edges. These outcomes concern different endpoints and must not be interpreted as a ranking.

\citet{LeeCloth2026} extend the integration of local tactile geometry and learning to a single-arm cloth manipulation system. Their preprint reports 96\% classification accuracy for four contact categories, submillimeter edge localization and 4.5-degree orientation error. These are perception metrics, not general cloth manipulation success rates. The progression from force-based regulation to local geometric control and learned contact recognition demonstrates why a single tactile modality is not a universal solution. The task determines what must be inferred, at what rate, and with what uncertainty.

\begin{table}[htbp]\centering\small\caption{Selected deformable manipulation studies and their distinct evidence endpoints. Values are author-reported, not directly comparable.}
\begin{tabularx}{\linewidth}{p{.22\linewidth}YYY}\toprule
Study & Observable & Control objective & Evidence endpoint\\\midrule
\citealp{KaboliDeform2017} & Tangential load, weight & Slip correction without damaging deformation & Tests with varying stiffness and mass distribution\\
\citealp{SheCable2021} & Local cable pose and friction & Sliding and centering & One meter, 2--3 regrasps\\
\citealp{Tirumala2022} & Magnetic tactile signal & Layer singulation & 180 real trials\\
\citealp{Sunil2023} & Cloth edge and pose & Edge acquisition and tracing & 90\% edge grasp success\\
\citealp{LeeCloth2026} & Contact class and edge pose & Cloth sliding and unfolding & 96\% contact classification\\\bottomrule
\end{tabularx}\end{table}

A benchmark should vary thickness, anisotropic stiffness, friction, topology, layer count and initial configuration independently. For a cloth, final coverage and corner visibility should be reported together with stretching, excessive forces and the number of failed grasps. For a cable, completion time, tangles, loss of contact and regrasp count are meaningful. For containers, peak deformation, spill events and recovery are relevant. The representation must be evaluated under changes in these physical factors, not only unseen visual appearances. An action-conditioned world model may forecast local contact transitions while a global estimator tracks shape; discrepancies should trigger targeted observations instead of blindly rolling out the model.

\section{Tactile foundation models}
Generalist action backbones such as pi-0 \citep{Black2024} provide a useful reference point. Tactile-VLA \citep{HuangVLA2025}, TaF-VLA \citep{HuangForce2026}, OmniVTLA \citep{Cheng2026}, and TacVLA \citep{ZhangTac2026} exemplify force-sensitive action generation, physical alignment, semantic alignment, and contact-aware fusion, respectively. These are distinct design choices, not interchangeable evidence of a universal tactile foundation model.

Foundation models are broadly pretrained models intended to support multiple downstream uses. For touch, the scale of a corpus alone is insufficient: interaction diversity, sensor diversity, transfer protocols and physical observability determine the strength of the evidence. We distinguish reusable tactile encoders, tactile-augmented language or action models, and tactile-native models pretrained on diverse physical interactions. These categories describe capabilities and training emphasis, not fixed model sizes.

T3 studies representation learning across diverse sensors and tasks \citep{Zhao2024}. Octopi explores tactile-language reasoning \citep{Yu2024}; tactile-enhanced VLA approaches seek to connect physical evidence to action generation.

A tactile-native foundation model should ideally support transfer to multiple physical inference and manipulation problems, preserve uncertainty and enable adaptation without requiring extensive new data. It need not use language, and it need not be a world model. Conversely, a model with a large language backbone may offer excellent semantic understanding without reliable physical prediction. The distinction matters when comparing model capabilities.
\begin{table}[htbp]\centering\small\caption{Model categories and minimum evidence for the corresponding capability.}
\begin{tabularx}{\linewidth}{p{37mm}YY}\toprule Category & Primary output & Evidence required\\\midrule
Reusable tactile encoder & Latent observation features & Held-out downstream probes\\
Tactile-language model & Descriptions or semantic inference & Grounded physical labels; uncertainty\\
Tactile-conditioned policy & Action or trajectory distribution & Closed-loop task performance\\
Foundation tactile model & Reusable physical representations or policies & Diverse pretraining and independent transfer\\
Tactile world model & Action-conditioned future belief or observation & Intervention prediction and planning utility\\
Integrated agent & Exploration, prediction, action and adaptation & Joint evaluation under physical distribution shifts\\\bottomrule\end{tabularx}\end{table}
\subsection{Evaluation of pretrained policies}
VLA research offers a route to language-conditioned behavior \citep{Kawaharazuka2025}, but the physical contribution of a tactile branch must be measured independently of the size and training diversity of its backbone. Use matched backbone, action head and training examples; compare no touch, temporally shuffled touch, calibrated touch and corrupted touch. A shuffled control tests whether apparent gains depend on real temporal evidence rather than data volume or regularization. Evaluate contact-phase errors and recovery, not just instruction completion. Distinguish adaptation of a frozen encoder from adaptation of the full policy; zero-shot claims should exclude target-domain tuning and hidden calibration beyond the declared protocol.

\subsection{Model-level comparison and the role of tactile pretraining}
TLA \citep{Hao2026} and VTLA \citep{ZhangVTLA2026} represent tactile-conditioned language/action architectures; their outputs are commands rather than necessarily explicit forecasts. Octopi-1.5 \citep{Yu2025} represents a different target, tactile semantic interpretation, while VLA-Touch \citep{Bi2026} separates higher-level reasoning from tactile refinement. A useful evaluation of these models must distinguish object descriptions, physical property inference, unseen instruction following and actual execution. A language description of softness is not a calibrated stiffness estimate, and a successful insertion does not demonstrate general tactile semantics.

FTP-1 \citep{Yuan2026} attempts heterogeneous tactile pretraining and adaptation, while T3 \citep{Zhao2024} primarily targets reusable representations. These methods differ in whether the transfer endpoint is a downstream encoder probe, an adapted policy, or autonomous execution without task-specific adaptation. Large-scale pretraining can improve performance but can also obscure dataset leakage when evaluation objects or interaction trajectories overlap with training. The appropriate comparison uses pretraining provenance and independently held-out object, task, sensor and robot partitions. In addition, compare a generic visual backbone, a tactile-specific encoder trained from scratch, frozen pretraining and full fine-tuning, with comparable downstream training budgets.
\begin{table}[htbp]\centering\small\caption{Representative foundation-model families; capability labels are not a ranking.}
\begin{tabularx}{\linewidth}{p{32mm}YY}\toprule Model & Primary design & Evidence to establish broader capability\\\midrule
TLA / VTLA \citep{Hao2026,ZhangVTLA2026} & Tactile-conditioned action tokens & New contact regimes and instructions\\
Tactile-VLA \citep{HuangVLA2025} & Continuous force-sensitive action & Calibrated force and language grounding\\
TaF-VLA \citep{HuangForce2026} & Force-aligned tactile representation & Cross-sensor physical consistency\\
OmniVTLA \citep{Cheng2026} & Semantic tactile alignment & Preservation of contact-level mechanics\\
Octopi-1.5 \citep{Yu2025} & Semantic reasoning and retrieval & Physical inference under unseen interactions\\
FTP-1 \citep{Yuan2026} & Heterogeneous tactile policy pretraining & Held-out robots with declared adaptation budgets\\\bottomrule
\end{tabularx}\end{table}

\subsection{Controlled comparisons of pretrained tactile encoders}
A study by \citet{Murooka2026} evaluates multiple encoders in a common diffusion-policy pipeline. In the representation experiment, each task has 32 demonstrations and the real-world evaluation spans four tasks. The shared experimental pipeline helps isolate the contribution of tactile input from the contribution of pretraining. The reported real-world mean success rates are 39.6\% for the camera baseline, 54.2\% for a tactile ResNet, and 67.4\% for Sparsh DINOv2. AnyTouch, T3 and UniT achieve 47.9\%, 48.6\% and 50.7\%, respectively. Thus pretraining does not guarantee improvement over a task-trained tactile baseline. In a separate adaptation experiment the fine-tuned Sparsh DINOv2 reaches 81.7\%, versus 65.3\% frozen and 38.8\% trained from scratch. These figures are author-reported and the separate experiments use different objects; they cannot be pooled. The study also reports a modest average benefit from action-conditioned intermediate training, with heterogeneous effects across tasks. This motivates evaluating adaptation strategies rather than assuming that a fixed encoder is universally preferable.
\begin{figure}[htbp]\centering
\begin{tikzpicture}[x=0.105cm,y=0.72cm,font=\small]
\foreach \v in {0,20,40,60,80,100}{\draw[gray!25] (\v,0)--(\v,6.1);\node[below,font=\scriptsize] at (\v,0){\v};}
\foreach \name/\v/\y in {Camera/39.6/5.5,Tactile ResNet/54.2/4.5,Sparsh DINOv2/67.4/3.5,AnyTouch/47.9/2.5,T3/48.6/1.5,UniT/50.7/0.5}{\node[anchor=east] at (-2,\y){\name};\fill[teal!80] (0,\y-0.27) rectangle (\v,\y+0.27);\node[anchor=west,font=\scriptsize] at (\v+1,\y){\v};}
\node[below] at (50,-0.45){Mean task success (\%)};
\end{tikzpicture}
\caption{Selected real-robot results from the common-policy representation experiment of \citet{Murooka2026}. Original plot of reported values, not a universal model ranking. All pretrained encoders in this comparison were fine-tuned.}\end{figure}
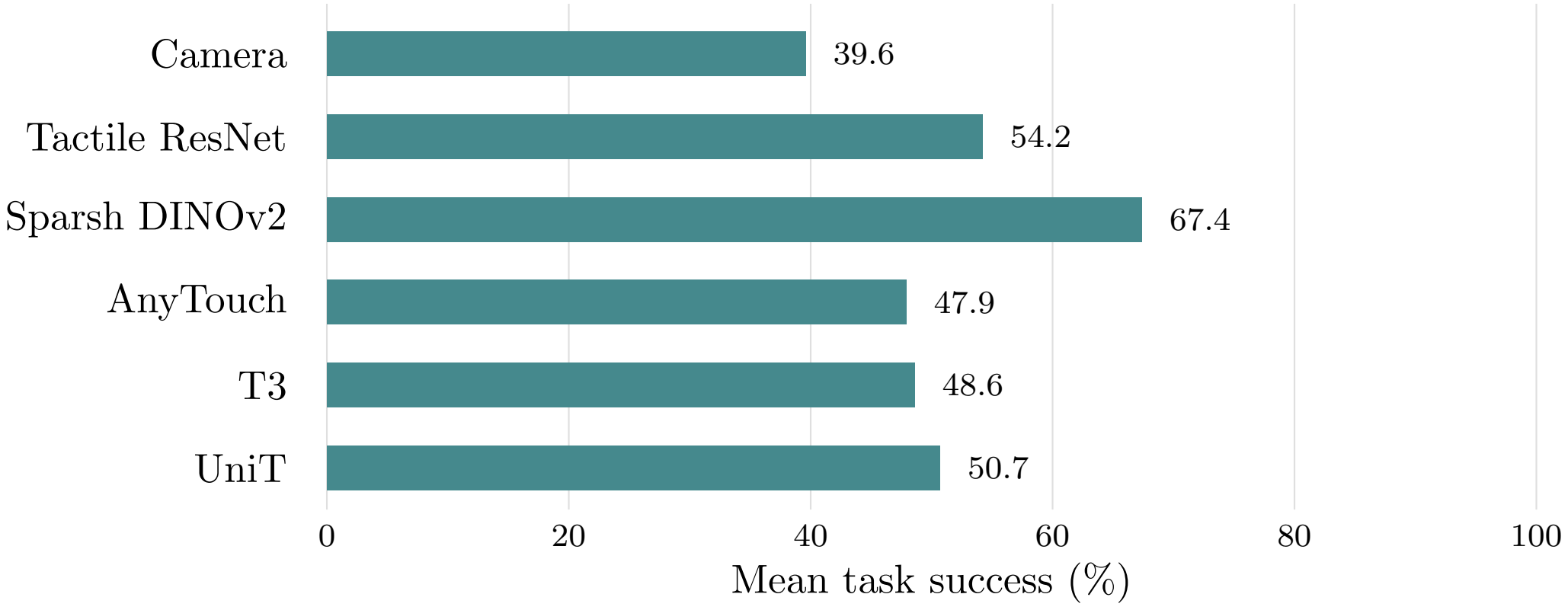
The results also reinforce a distinction between sensor-family transfer and morphology-aware learning. Sparsh-skin \citep{SharmaSkin2025} uses kinematic and tactile histories from magnetic skin distributed over an Allegro hand, with self-distillation on unlabeled interactions. Its authors report improvements exceeding 41\% over prior approaches and 56\% over end-to-end learning on their evaluation suite. These relative improvements do not directly compare with optical fingertip results. Rather, the work demonstrates the importance of representations that encode sensor location and hand configuration, and motivates tests on novel skin layouts and contact topologies.

A complementary cross-sensor result is the few-sample domain adaptation method of \citet{JingQian2025}, which reports 89.8\% recognition accuracy on its DIGIT dataset and up to 86\% real-robot shape recognition success. The method adapts optical sensor image style and content using unlabeled target data. Recognition transfer is useful but should not be equated with transferable force control or generalization to magnetic or capacitive sensing.

\section{World models for physical intelligence}
ViTacWorld \citep{HuangWorld2026} and ReTouch \citep{ZhangRetouch2026} illustrate emerging directions in visuo-tactile prediction and online refinement. Adaptive contact-implicit MPC \citep{HuangMPC2024} provides a complementary perspective in which explicit mechanics and online residual learning can be combined. Predictive foundation models should be compared against such structured alternatives, particularly under physical distribution shifts.

\subsection{Predictive models and action generators}
An action policy estimates what to do. A world model estimates what may happen if an action is executed. A stochastic latent dynamics model can be written as
\begin{align}
z_t&\sim q_\phi(z_t\mid h_t),\\
z_{t+1}&\sim p_\theta(z_{t+1}\mid z_t,a_t,e),\\
y_{t+1}&\sim p_\omega(y_{t+1}\mid z_{t+1},e,\psi).
\end{align}
A physically useful latent state should preserve contact modes, deformation, forces and uncertainty to the extent required by downstream decisions. It need not reconstruct all sensor pixels. Forecasting a visually plausible future is insufficient if the model predicts an incorrect wrench or fails to identify a collision.

Earlier tactile model-predictive control and interactive inference work provides foundations for contemporary world models \citep{Oller2023,XuShe2024,Dutta2025}. RoboPack models latent physical properties through tactile-informed dynamics \citep{Ai2024}. A goal-conditioned future generator is distinct from an interventional dynamics model that can evaluate arbitrary candidate actions.
\subsection{Counterfactual prediction and identifiability}
An extension to articulated objects was presented in the workshop study of \citet{DuttaArticulated2024}, combining push--pull exploration and differentiable filtering with graph-based interaction models. Articulation introduces hidden joint properties and configuration-dependent dynamics. This study motivates structured world models that distinguish latent object parameters from time-varying state, although workshop evidence should not be counted as independent confirmation of overlapping later journal results.

For planning, the relevant quantity is the outcome distribution under a chosen intervention, $p(y_{t+1:t+H}\mid h_t,\mathrm{do}(a_{t:t+H-1}))$. Observational correlations may not identify this distribution if the training policy selects actions based on hidden variables or avoids important contact modes. Data collection should include controlled variation of actions, contact conditions and properties, within safety limits. A model must distinguish interpolation within observed behavior from extrapolation to new physical interventions.

Long-horizon prediction should represent uncertainty arising from unobserved physical state and model error. An ensemble, probabilistic latent model or calibrated prediction intervals can provide useful signals, but uncertainty methods must be tested on held-out interventions. Overconfidence is especially harmful when a planner exploits model errors to choose unrealistic actions.
\subsection{Planning with predictive physical models}
A belief-space planning objective can jointly optimize task reward, information gain and risk:
\begin{equation}
\max_{a_{t:t+H-1}}\E\!\left[\sum_{k=0}^{H-1}\gamma^k(r_k+\lambda I_k-c_k)\right],\quad
\Pr(g_j(x_k,a_k)>0)\leq\epsilon_j.
\end{equation}
Here $g_j$ defines a constraint violation and $\epsilon_j$ is a risk tolerance. The controller executes a short prefix, updates its belief and replans. Practical implementations may use sampling-based MPC, differentiable optimization, policy proposals or hybrid methods. Guarantees depend on model assumptions, calibration and the controller; this formulation alone does not guarantee safety.
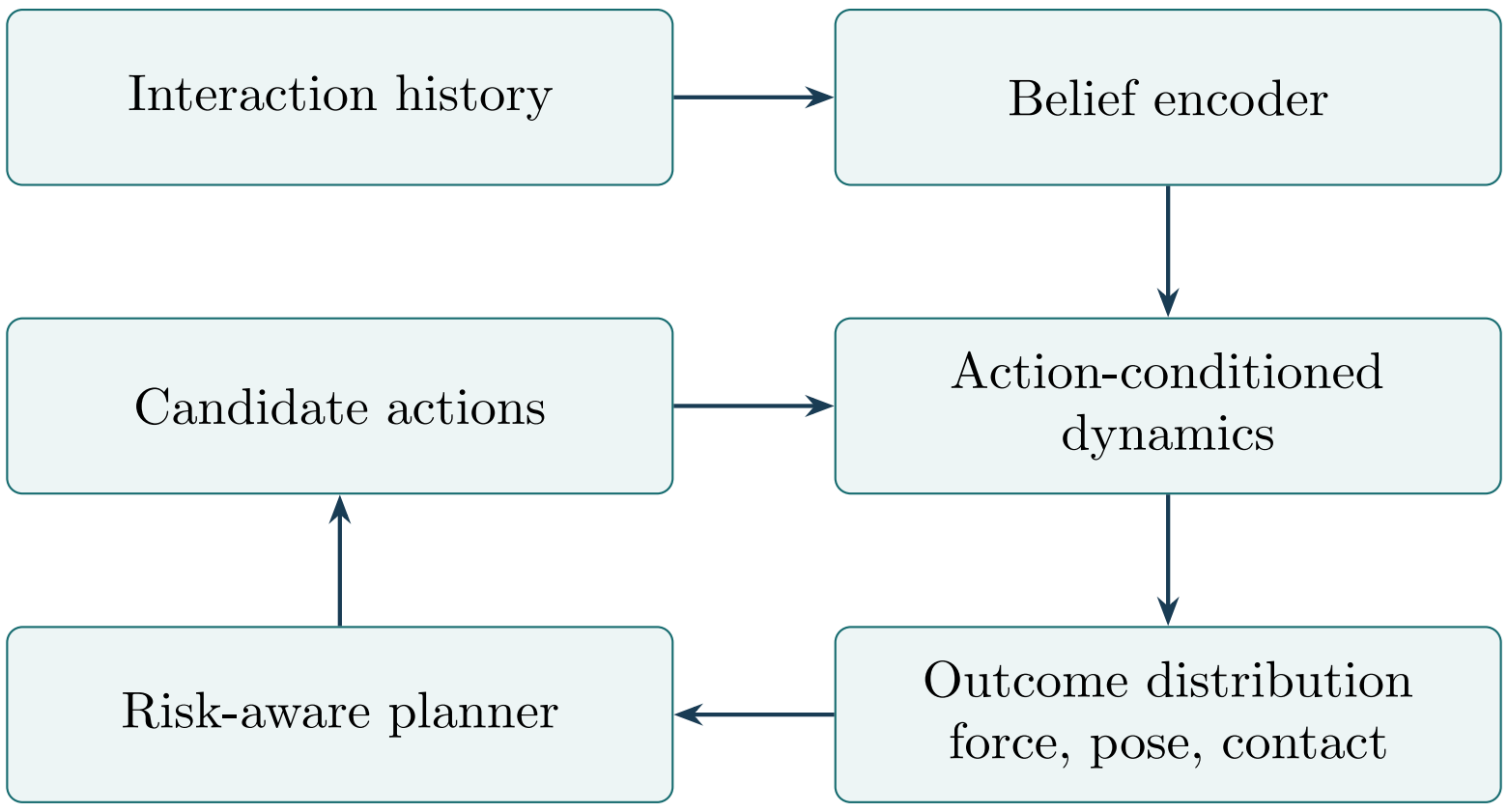
\begin{figure}[htbp]\centering
\begin{tikzpicture}[node distance=9mm and 11mm]
\node[block] (h) {Interaction history};
\node[block,right=of h] (z) {Belief encoder};
\node[block,below=of z] (d) {Action-conditioned\\dynamics};
\node[block,left=of d] (a) {Candidate actions};
\node[block,below=of d] (o) {Outcome distribution\\force, pose, contact};
\node[block,left=of o] (p) {Risk-aware planner};
\draw[arr](h)--(z);\draw[arr](z)--(d);\draw[arr](a)--(d);\draw[arr](d)--(o);\draw[arr](o)--(p);\draw[arr](p)--(a);
\end{tikzpicture}
\caption{Proposed action-conditioned world-model architecture. Candidate actions are evaluated using predicted outcomes rather than generated solely from observation similarity.}\end{figure}
\subsection{Multi-horizon prediction and intervention tests}
Prediction error should be reported separately for free motion, initial contact, sustained sliding and separation, because average pixel or latent error can hide rare but consequential transitions. An action-conditioned model should predict distinct futures for distinct candidate actions applied to the same initial belief. A matched intervention test can reset the initial configuration and apply bounded alternatives; repeated trials quantify stochasticity. For uncertain outcomes, proper scoring rules such as negative log likelihood or Brier score for contact events complement mean squared errors. A model can have good one-step prediction yet fail long-horizon rollout because small errors change contact modes. Replanning with new observations is therefore part of evaluation, not an optional postprocessing step. Compare against analytic contact models, recurrent predictors, and reactive policies under matched computational budgets.

\subsection{Recent predictive systems and decision utility}
Recent preprints offer more direct tests of predictive tactile learning. TacForeSight \citep{Zang2026} predicts short-horizon tactile latent evolution using wrist force and torque as conditioning variables, then incorporates anticipated contact into action selection. This is a compact predictive policy design, not by itself evidence that arbitrary commanded actions can be simulated. HiTac-WAM \citep{XueHi2026} instead predicts a hierarchy of contact, deformation and slip risk for candidate action chunks and uses the predictions to rank them. The reported improvement from forecast-guided selection on its three evaluated tasks is important evidence for decision utility, but does not establish transfer to different sensing principles or dexterous hand morphologies. ViTacWorld \citep{HuangWorld2026} uses action-conditioned synthetic rollouts for policy training and evaluation. This raises an additional validation problem: a world model can reproduce its own assumptions while generating trajectories that are mechanically infeasible in reality. A real-robot holdout remains indispensable.

\begin{table}[htbp]\centering\small\caption{Selected author-reported results from recent preprints and project reports. Protocols differ; values must not be interpreted as a cross-method ranking.}
\begin{tabularx}{\linewidth}{p{27mm}p{32mm}YY}\toprule Study & Evaluation setting & Reported result & Limitation of inference\\\midrule
TouchWorld \citep{Zhou2026} & Six long-horizon tasks & 65.0\% clean; 53.7\% with perturbation; reported gains of 15.7 and 18.5 percentage points & Evidence specific to reported tasks and baseline\\
HiTac-WAM \citep{XueHi2026} & Chip grasp, erasing, USB insertion & Mean success 31.1\% without forecast selection, 61.1\% with selection, 72.2\% full system & Separate prediction benefit from full-system benefit\\
ViTacWorld \citep{HuangWorld2026,ViTacProject2026} & Four tasks, two policy architectures; project report & Expert-only mean 43.0\%; augmentation rounds 67.5\% and 79.5\% & Synthetic rollout selection and real-data adaptation affect comparison\\\bottomrule
\end{tabularx}\end{table}

Evaluate conditional prediction error, candidate-action ranking and closed-loop task cost separately. Accurate reconstruction need not imply correct risk ranking. Comparisons with reactive and analytic controllers require matched sensing, compute and feedback rates; report risk calibration and controller overrides.

\subsection{Prediction as a reference for online correction}
TacPAC links contact prediction to online execution \citep{MaTacPAC2026}. The method stores the predicted contact and plan representation, then compares incoming touch with that reference to modify the unexecuted portion of the action chunk. The authors report mean success of 64\% versus 22\% for the vision-only base model across five real-robot tasks, and a 20.7-fold reduction in computation for one correction relative to regenerating the chunk. The preprint's evidence is specific to its architecture and tasks; computational savings do not establish hard real-time guarantees or contact stability. prediction error can serve as a physically meaningful feedback signal rather than merely a training loss.
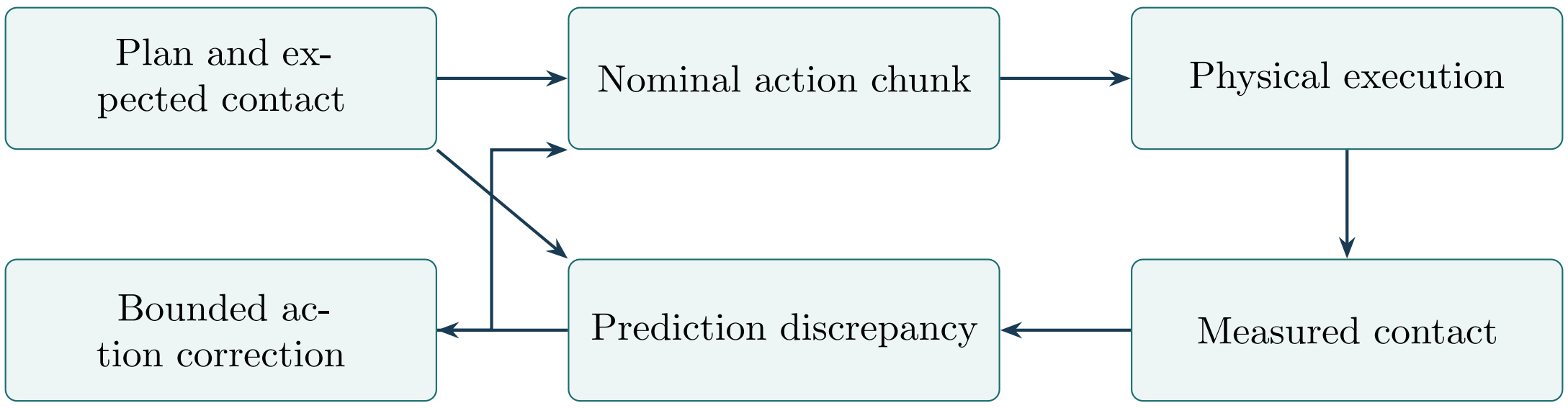
\begin{figure}[htbp]\centering
\begin{tikzpicture}[node distance=10mm and 12mm,block/.append style={text width=37mm,minimum height=13mm}]
\node[block] (plan) {Plan and expected contact};
\node[block,right=of plan] (cmd) {Nominal action chunk};
\node[block,right=of cmd] (plant) {Physical execution};
\node[block,below=of plant] (obs) {Measured contact};
\node[block,below=of cmd] (err) {Prediction discrepancy};
\node[block,below=of plan] (fix) {Bounded action correction};
\draw[arr] (plan)--(cmd);\draw[arr] (cmd)--(plant);\draw[arr] (plant)--(obs);\draw[arr] (obs)--(err);\draw[arr] (plan.south east)--(err.north west);\draw[arr] (err)--(fix);\draw[arr] (fix.east) -- ++(5mm,0) |- (cmd.south west);
\end{tikzpicture}
\caption{Conceptual distinction between nominal prediction and execution-time correction, motivated by TacPAC and earlier predictive controllers. This is a proposed generic architecture, not a reproduction of the published network.}\end{figure}
Vary the timing of unexpected contact within the action chunk and measure detection delay, correction delay, peak force and recovery probability. Compare predicted-reference correction with reactive feedback and full replanning under identical force and workspace limits.

\section{Integrated architectures and real-time physical control}
A generalist agent needs semantic task understanding, predictive interaction reasoning and high-frequency feedback. These processes operate on different timescales. Semantic models can propose goals and contact strategies; intermediate models estimate feasible trajectories and force references; local controllers regulate impedance and respond to unexpected contact. The key challenge is the bidirectional interface: local contact events must be able to interrupt higher-level commands, and high-level plans must communicate physical constraints.

Define total reaction latency $\tau=\tau_{\rm sense}+\tau_{\rm transfer}+\tau_{\rm inference}+\tau_{\rm actuation}$. A high sensor sampling rate does not imply a fast closed loop. Delay and jitter should be measured from physical event to corrective action, and control stability assessed for the complete system. Reactive diffusion and tactile MPC are examples of different approaches to this issue \citep{Xue2025,XuShe2024}. Model size should not be used as a proxy for physical capability.

A practical design is to let a foundation policy propose behavior while a predictive physical model checks short-horizon outcomes and a constrained controller enforces admissible commands. If contact evidence is inconsistent with predictions, the system can pause, reduce force, re-estimate state or request replanning. The appropriate fallback depends on the task; an abrupt stop can itself be unsafe during load-bearing contact.
\subsection{Latency-aware evaluation}
ImplicitRDP \citep{ChenRDP2025} illustrates ongoing work on multirate visual-force architectures. In practice the relevant latency includes sensor exposure, readout, preprocessing, transport, inference, scheduling and actuation. The distribution of end-to-end delays matters more than a nominal model frequency. For a periodic loop, deadline misses should be measured under concurrent inference and communication load. A conservative controller can retain independent force and velocity bounds when a high-level prediction becomes stale. Report both task performance and missed deadlines; fast execution without contact stability is not a useful performance gain.

\subsection{Multi-rate control, intervention and physical safety}
A robust architecture separates deliberation from regulation without making the two independent. A high-level model specifies a task and permissible contact constraints; a predictive layer selects an action reference; a fast feedback controller regulates force, impedance or motion; and an event monitor reports violations and requests replanning. The interface should include a validity horizon and uncertainty rather than passing only a sequence of Cartesian poses. For example, an insertion reference should specify permissible force and an escape or recovery condition. A semantic planner's assertion that an action is safe is not a physical guarantee. Safety requires independent limits, validated control behavior and a fallback mode whose assumptions are appropriate for the robot.
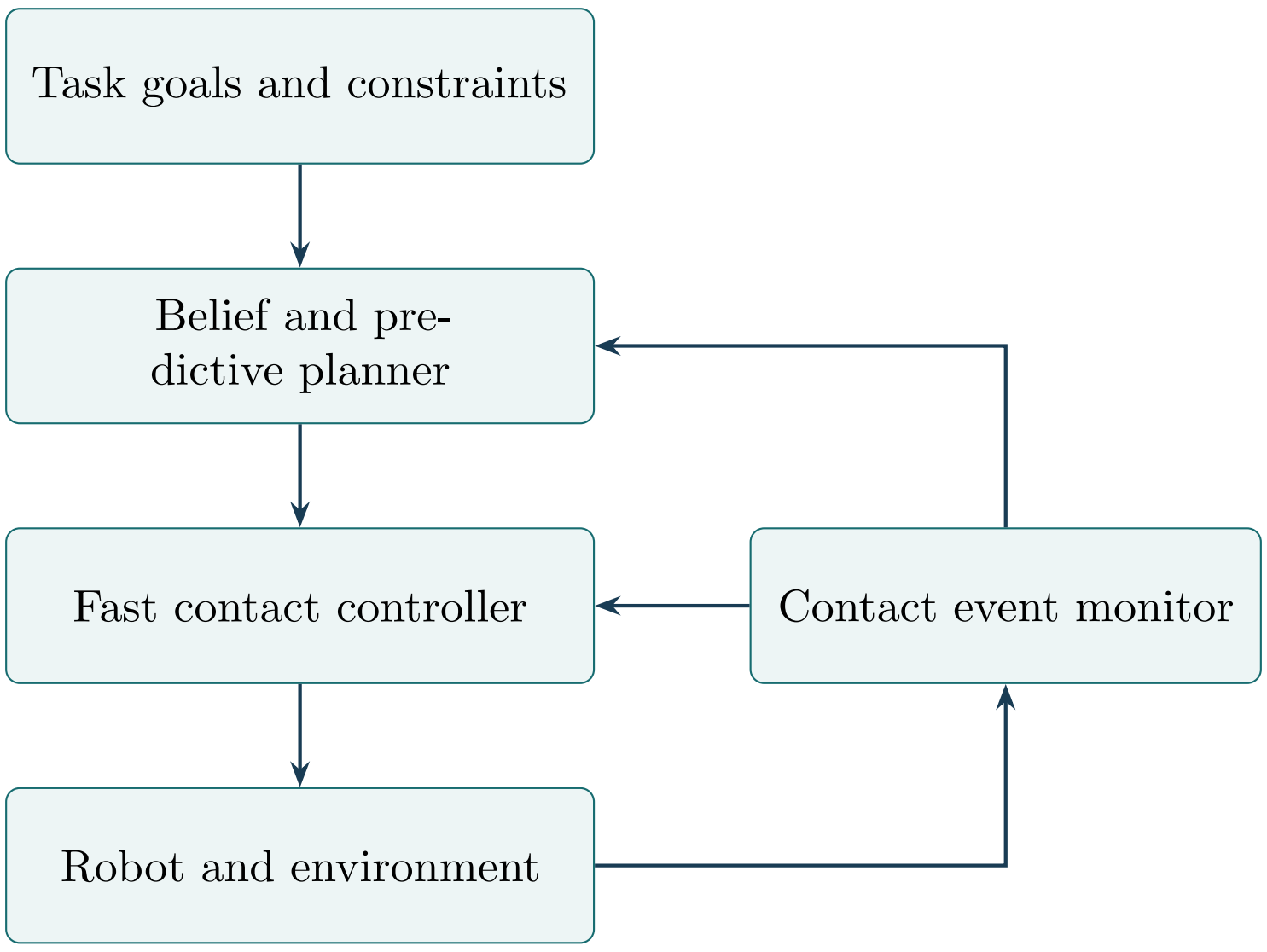
\begin{figure}[htbp]\centering
\begin{tikzpicture}[node distance=8mm and 12mm]
\node[block,text width=43mm] (task) {Task goals and constraints};
\node[block,text width=43mm,below=of task] (plan) {Belief and predictive planner};
\node[block,text width=43mm,below=of plan] (ctrl) {Fast contact controller};
\node[block,text width=43mm,below=of ctrl] (env) {Robot and environment};
\node[block,text width=37mm,right=of ctrl] (event) {Contact event monitor};
\draw[arr] (task)--(plan);\draw[arr] (plan)--(ctrl);\draw[arr] (ctrl)--(env);\draw[arr] (env.east)-|(event.south);\draw[arr] (event.north)|-(plan.east);\draw[arr] (event.west)--(ctrl.east);
\end{tikzpicture}
\caption{Proposed multi-rate architecture. A local event monitor triggers correction or deliberative replanning; physical constraints must be enforced independently of semantic predictions.}\end{figure}

A meaningful latency evaluation reports the distribution, not just the mean, of end-to-end delay, including image acquisition, synchronization, preprocessing, model inference, communication and actuator response. Deadline misses matter more than average throughput during slip or impact. Time-domain tests should use independently instrumented contact events and include network or inference jitter. A smaller local tactile processor may outperform a larger centralized model on such tests even if its representation benchmark accuracy is lower.

\section{Generalization, adaptation and lifelong learning}
TactAlign \citep{Wi2025} addresses human-to-robot transfer through tactile alignment, whereas TactX \citep{Park2026} targets shared tactile representations. TacSL \citep{Akinola2025} and bottlenecked latent reconstruction \citep{Yang2026} illustrate complementary simulation-based and representation-based routes to transfer. Each requires explicit reporting of target-domain access.

\subsection{Separating transfer axes}
Dense-to-sparse point cloud adaptation \citep{MuraliSparse2022} addresses a related observation-distribution shift: a model trained with dense geometric observations must remain useful when only sparse observations are available. This is relevant to local tactile exploration, but recognition across sampling densities should not be equated with transfer across sensor transduction mechanisms or action spaces.

Report transfer separately across geometry, material, friction, compliance, task, sensor instance, transduction technology, embodiment, and environment, including compound shifts.

Zero-shot should mean no target-domain parameter update or target task demonstrations, with any calibration disclosed. Few-shot should state the number and nature of examples. Fine-tuning should report data and compute budgets. A frozen representation with a trained downstream head demonstrates feature transfer, not zero-shot policy execution. Cross-embodiment evaluation should document action mapping, kinematic constraints, and whether hardware was shared.
\subsection{Simulation and physical data}
Sim-to-real transfer faces errors in contact dynamics, friction, material deformation and transduction. Tactile simulation can render optical measurements or approximate force fields, but a realistic image is not sufficient if the underlying mechanics are wrong. Simplified observations may be appropriate when they preserve decision-relevant information. Church et al. demonstrate the translation of tactile images from real-to-simulcast \citep{Church2022}; other approaches use privileged training or calibrated latent representations. Each strategy addresses a different source of mismatch.

Label synthetic and physical experience separately; include failed trials and corrective actions in physical data.
\subsection{Continual adaptation}
Tactile sensors wear and drift, and environments change. A continual learner must distinguish changes in object properties from changes in the sensing interface. Calibration routines, uncertainty detection, replay and modular adaptation can mitigate catastrophic forgetting. Online updates should be bounded by safety checks, with rollback when new behavior degrades established capabilities. Long-duration tests should report maintenance, recalibration and failure rates rather than only short laboratory demonstrations.
\paragraph{Simulation fidelity.} UniVTac \citep{ChenSim2026} and ManiSkill3 \citep{Tao2024} represent complementary simulation infrastructure. Visual realism alone cannot establish contact realism. Calibration should compare simulated and real force-displacement curves, contact patch evolution and slip transitions over a range of loads and speeds. Distinguish simulator parameter fitting, real-to-sim observation adaptation, policy fine-tuning and zero-shot deployment. Report the amount of target physical data consumed by each step. An apparently robust policy may simply operate in a regime where contact geometry is insensitive to the modeled friction; evaluate perturbations explicitly to establish the limits of transfer.

\subsection{Transfer under compound physical shifts}
Cross-sensor alignment can map readings from different devices into a common space \citep{Rodriguez2025,Gupta2025,ChenTransfer2026}. A pairwise mapping, however, may require retraining for every sensor pair, and an invariant feature can discard quantities that only one sensor observes. Few-sample style-to-content transfer \citep{JingQian2025} addresses one aspect of this problem. Human-to-robot tactile alignment \citep{Wi2025} and robot-free demonstrations \citep{Xu2025a} reduce other barriers but cannot remove differences in kinematics, contact morphology or actuation. The test should explicitly identify observation-space transfer separately from action-space transfer. Evaluation with the same gripper and a different camera is not cross-embodiment transfer.

For continual learning, distinguish rapid state estimation from sensor recalibration and policy updates. Measure forgetting, adaptation after sensor replacement and detection of distribution shifts. Count calibration examples, unlabeled target data, demonstrations and physical trials in the adaptation budget.

TacSL \citep{Akinola2025}, UniVTac \citep{ChenSim2026} and GPU simulation \citep{Tao2024} enable scalable training. Real-to-sim translation \citep{Church2022} and simplified shear/normal sensing \citep{Yin2025a} address observation mismatch. Separate mechanical model error from rendering error: friction randomization cannot restore an omitted contact mode.

\section{Datasets, benchmarks and evidence standards}
Touch and Go \citep{Yang2022} and touch--vision--language alignment data \citep{Fu2024} provide complementary forms of supervision. TacVerse and HapTile \citep{Wei2026,Alian2026} target cross-sensor perception and contact-rich imitation, respectively. Open X-Embodiment \citep{ONeill2024} offers a broader precedent for heterogeneous robot data, but its scale should not be equated with the volume of action-aligned tactile experience.

A tactile dataset is not simply a set of images. To support physical inference, it should include synchronized actions, realized motion, timestamps, contact locations where available, sensor configuration and calibrated physical measurements. Data provenance should describe sampling, exploration policy, object identity, sensor instance, contact conditions and failure cases. Training and evaluation partitions must avoid leakage across repeated contacts and object instances.

We propose a benchmark suite comprising controlled physical-property inference, grasp robustness, precision insertion, dexterous manipulation and distributed contact. Each task should include modality ablations with matched compute and training budgets, uncertainty calibration, and controlled perturbations. The strongest evidence of tactile benefit is an intervention showing improved performance or reduced risk when tactile information is available, all else being comparable.
\begin{table}[htbp]\centering\small\caption{Proposed reporting checklist for tactile learning and world-model evaluation.}
\begin{tabularx}{\linewidth}{p{38mm}Y}\toprule Aspect & Minimum reporting requirement\\\midrule Data & Interaction episodes, duration, sensors, actions, failures, splits\\
Physical inference & Ground-truth method, uncertainty, property range, error and calibration\\
Prediction & Horizon, held-out interventions, contact-mode and force errors\\
Policy & Success with confidence intervals, task difficulty, recovery and damage\\
Tactile contribution & Matched vision-only, proprioception and tactile ablations\\
Transfer & Explicit held-out axes; calibration and adaptation budget\\
Timing & Sensor rate, inference delay, feedback frequency, jitter\\
Reproducibility & Code, dataset, hardware and calibration details where possible\\\bottomrule\end{tabularx}\end{table}
\subsection{Dataset provenance and benchmark leakage}
The robot-collected touch--vision--language dataset RCT \citep{HeRCT2026} provides an example of recording force and indentation together with tactile frames and material annotations. Its contact-sequence identifiers support splitting data by physical acquisition event rather than by individual frames. For tactile foundation models, a useful evaluation matrix additionally records whether the test material, object instance, sensor unit, sensing technology and interaction protocol appeared in pretraining. Leave-one-frame-out testing of adjacent frames is not evidence of physical generalization. A model trained on several public datasets must also be checked for overlapping source trajectories before comparing its downstream scores against models trained on those same resources.

\subsection{Dataset evidence and split design}
Touch100k \citep{ChengData2025} addresses touch-language-vision representation, while portable collection \citep{ZhuWild2026} provides a route to action-related manipulation data. Semantic pairs and action-aligned episodes are complementary rather than interchangeable. The former can support attribute retrieval, the latter dynamics and control. A minimum split hierarchy separates physical object instances, material families, sensor units, sensor technologies, robot morphologies and tasks. A held-out combination test additionally varies several axes simultaneously. Dataset size should be reported as independent interaction episodes and duration as well as frames; consecutive frames are strongly correlated. Public data cards should document consent where relevant, licensing and calibration procedures.
\begin{table}[htbp]\centering\small\caption{Recommended evaluation metrics by physical capability.}\begin{tabularx}{\linewidth}{p{34mm}YY}\toprule Capability & Primary metrics & Essential controls\\\midrule Physical inference & Error, interval coverage, calibration & Known load and geometry\\ Prediction & Multi-horizon error, event likelihood & Alternative action trials\\ Grasp & Success, slip, damage, force margin & Held-out mass and friction\\ Dexterity & Completion, recovery, contact transitions & Matched action and time budget\\ Transfer & Performance versus adaptation data & Explicit held-out sensor and task\\ Deployment & Cycle time, deadline misses, wear & Long-duration repeated operation\\\bottomrule\end{tabularx}\end{table}

\subsection{Dataset design for physical identifiability}
Tactile datasets serve different endpoints: semantic alignment, encoder pretraining, action prediction, physical parameter inference and control. Touch and Go \citep{Yang2022} and TVL \citep{Fu2024} support cross-modal learning; TacVerse \citep{Wei2026} targets multi-sensor optical evaluation; HapTile \citep{Alian2026} connects haptic evidence to action demonstrations. Their samples should not be pooled as though each frame were an independent manipulation episode. A million frames from repeated static contacts can contain less useful information about action consequences than a smaller collection of deliberately varied trajectories. Dataset documentation should identify sensor configuration, calibration, synchronized commanded and realized motion, timestamps, contact geometry and task outcome. Include unsuccessful interactions and bounded interventions when ethically and mechanically feasible.
\begin{table}[htbp]\centering\small\caption{Dataset and benchmark families by supported evaluation. The listed endpoints are intended uses, not proof of broad generalization.}
\begin{tabularx}{\linewidth}{p{32mm}YY}\toprule Resource & Main role & Essential held-out test\\\midrule
Touch and Go \citep{Yang2022} & Human-collected vision and touch & Object and collection-session split\\
TVL \citep{Fu2024} & Touch--vision--language correspondence & Physical attributes and unseen object identity\\
TacVerse \citep{Wei2026} & Multi-sensor optical perception & Held-out sensor and contact regime\\
HapTile \citep{Alian2026} & Haptic-informed action demonstrations & Task and trajectory-level split\\
SoftVTBench \citep{JingSoft2026} & Deformation-aware manipulation & Material and deformation regime shift\\\bottomrule
\end{tabularx}\end{table}

Frame-level statistics can overstate effective sample size because adjacent observations are correlated. Independent episodes, objects or trials provide more appropriate units of analysis. Predefine success criteria, report trial counts and interval estimates, and disclose failed runs. Matched comparisons should control for model capacity, pretraining exposure, demonstrations and controller rates. When reporting multiple tasks, distinguish macro-averages from pooled episode averages and provide task-level results. A benchmark should include sensory degradation and physical disturbances, not merely new visual scenes. An open leaderboard is useful only when the underlying partition and adaptation rules are stable and auditable.

\section{Computational efficiency and industrial deployment}
Application-specific constraints are particularly evident in agri-food manipulation \citep{Mandil2023}, where variable and delicate materials challenge sensor integration and physical control. Such applications motivate task-specific trade-offs rather than a universal ranking of tactile technologies.

Large foundation models may be appropriate for semantic reasoning but local tactile processing should meet stringent physical deadlines. Event-driven sensing, sparse representations, compact recurrent models and hardware acceleration can reduce data movement and inference cost. Neuromorphic or analog approaches are research opportunities when they meet accuracy, robustness and calibration requirements; energy savings should be measured at system level, including sensing and conversion overhead.

Industrial settings introduce repeatability requirements, cycle-time constraints, contamination, maintenance and integration with existing controllers. A sensor that performs well on a short laboratory benchmark may fail to meet service-life or packaging requirements. Evaluation should include repeated operation under realistic tooling and environmental variation. Safety-critical use requires independent risk assessment, validated limits and appropriate fallback mechanisms. Learned confidence is not a substitute for certified safety functions.
\subsection{Asynchronous tactile processing}
\citet{Taunyazov2020} presents event-driven visual--tactile sensing with a neuromorphic fingertip and a spiking multimodal network. Event-driven processing is relevant when sparse contact changes require fast responses or when many sensing elements compete for communication bandwidth. However, sparsity alone does not establish energy savings at system level: the sensor interface, preprocessing, accelerator, communication and actuator deadlines must be measured together. Sustained loads and slowly varying signals may also require periodic state estimates or complementary continuous sensing. An appropriate benchmark reports energy per successful manipulation episode alongside latency distributions, force violations and task success.

\subsection{Event-based sensing, neural coding and hardware co-design}
An asynchronous electronic skin need not use an optical transducer. ACES \citep{LeeACES2019} demonstrated a parallel event communication architecture on arrays of up to 240 artificial mechanoreceptors, reporting a 1 ms readout latency. This is a communication result, not a guarantee of millisecond closed-loop robot response. NeuroTac couples compliant optical mechanics to an event camera: \citet{Brayshaw2024} report 95\% texture classification accuracy and demonstrate the trade-off between network activity, size and recognition performance. The relationship between velocity and texture is particularly relevant to action-dependent perception: a representation should preserve velocity when needed for control while suppressing it only when texture identification is the intended output.
The architecture perspective of \citet{Sandamirskaya2022} and the electronic-skin perspective of \citet{LiuSkin2022} motivate co-design of transduction, event encoding, computing and motor control. Dense frame-based processing remains suitable for some geometry estimation tasks; sparse events may be advantageous for rapid changes, but cannot alone guarantee faithful static load estimation. Oscillatory, spiking and conventional neural implementations should be tested under equivalent sensing and actuation conditions. A defensible efficiency measure is total energy per successful, constraint-respecting episode, including idle power and host processing. Report tail latency and missed deadlines, not only mean inference time.
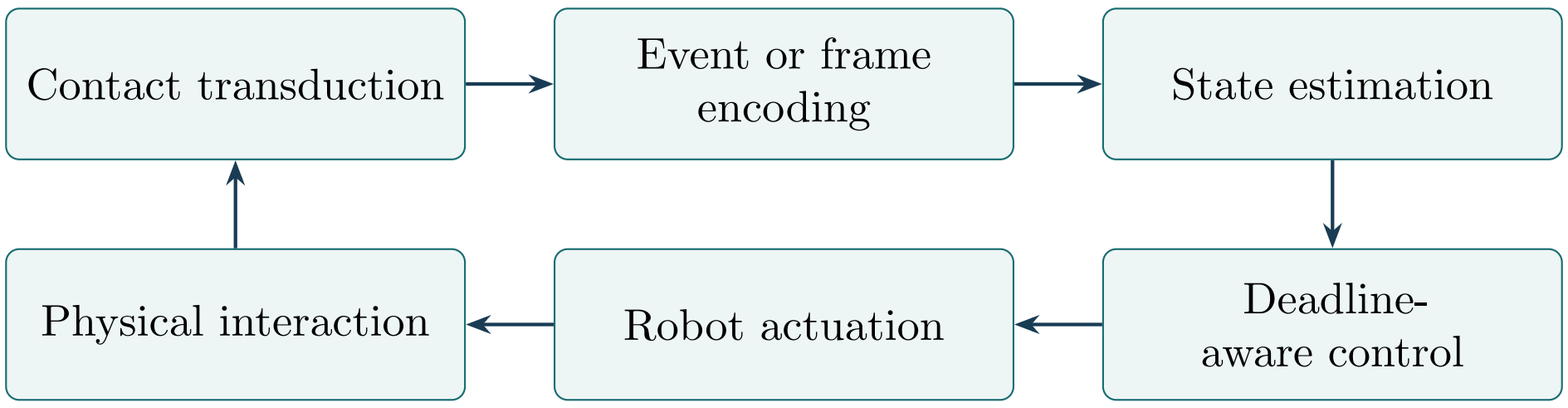
\begin{figure}[htbp]\centering
\begin{tikzpicture}[font=\small, node distance=7mm]
\node[block,text width=34mm] (s) {Contact transduction};
\node[block,text width=34mm,right=of s] (e) {Event or frame encoding};
\node[block,text width=34mm,right=of e] (i) {State estimation};
\node[block,text width=34mm,below=of i] (c) {Deadline-aware control};
\node[block,text width=34mm,left=of c] (a) {Robot actuation};
\node[block,text width=34mm,left=of a] (w) {Physical interaction};
\draw[arr] (s)--(e);\draw[arr] (e)--(i);\draw[arr] (i)--(c);\draw[arr] (c)--(a);\draw[arr] (a)--(w);\draw[arr] (w)--(s);
\end{tikzpicture}
\caption{Proposed end-to-end measurement boundary for tactile computing. Energy and latency measurements must encompass the complete perception--action loop, not just neural inference.}\end{figure}

\subsection{Energy, maintainability and industrial evidence}
Event-driven tactile processing \citep{Taunyazov2020} motivates a different compute architecture from fixed-frame image processing. Asynchronous events can represent abrupt changes efficiently when event rates remain sparse, whereas dense activity or continuous static estimation can eliminate the benefit. Spiking or neuromorphic implementations should be evaluated on measured end-to-end energy, latency and manipulation performance, including sensor, communication, preprocessing and conversion overhead. A theoretical count of arithmetic operations is insufficient evidence of system-level efficiency. A fair comparison holds task, sensor and control requirements constant while varying the computational implementation.

Manufacturing value depends on yield, cycle time, damage, availability and maintenance. Compare tactile assembly against tuned industrial force and vision controllers; distinguish laboratory demonstrations, pilot deployments and sustained operation.

Qualification requires repeated production-like cycles with variations in tolerance, alignment, contamination and sensor age. Report cycle-time distributions including recovery and restart, protective stops and calibration drift. Safety functions require independent validation.

\begin{table}[htbp]\centering\small\caption{Proposed qualification matrix for tactile-enabled production systems; these are evaluation recommendations, not reported industrial outcomes.}
\begin{tabularx}{\linewidth}{p{.25\linewidth}YY}\toprule
Operation & Physical variation & Required outcome measurements\\\midrule
Precision assembly & Alignment, tolerance, friction & First-pass yield, jamming, peak wrench, cycle time\\
Flexible cable routing & Stiffness, routing, surface wear & Completion, regrasp count, damage, tangles\\
Soft component handling & Compliance, mass, geometry & Deformation, slip, recovery, damage rate\\
Shared workspace & Contact location and disturbance & Detection delay, protective response, false stops\\
Long-running production & Calibration drift, sensor replacement & Downtime, recalibration cost, retained performance\\\bottomrule
\end{tabularx}\end{table}

Compare engineered, non-tactile learned and tactile-enabled controllers under comparable training budgets. Avoided defects and recovery costs determine economic value alongside sensor packaging and maintenance.

\section{Research roadmap}
The unresolved research problem is to connect sensor observability and deliberate physical experimentation to transferable inference, intervention prediction and responsive control.

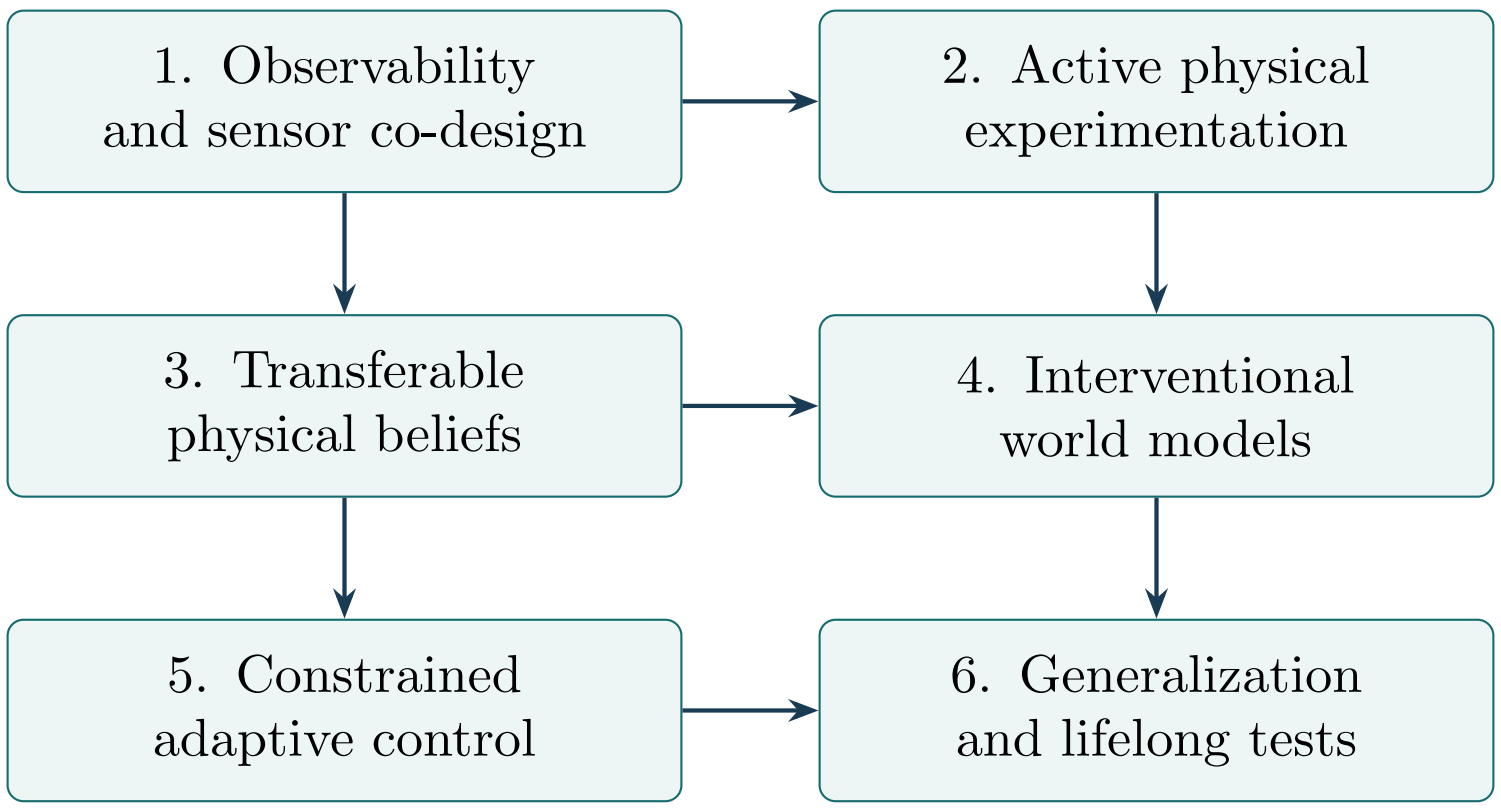
\begin{figure}[htbp]\centering
\begin{tikzpicture}[node distance=8mm and 9mm,block/.append style={text width=42mm}]
\node[block] (a) {1. Observability\\and sensor co-design};
\node[block,right=of a] (b) {2. Active physical\\experimentation};
\node[block,below=of a] (c) {3. Transferable\\physical beliefs};
\node[block,right=of c] (d) {4. Interventional\\world models};
\node[block,below=of c] (e) {5. Constrained\\adaptive control};
\node[block,right=of e] (f) {6. Generalization\\and lifelong tests};
\draw[arr](a)--(b);\draw[arr](b)--(d);\draw[arr](c)--(d);\draw[arr](a)--(c);\draw[arr](c)--(e);\draw[arr](d)--(f);\draw[arr](e)--(f);
\end{tikzpicture}
\caption{Proposed research roadmap. Arrows indicate dependencies, not a mandatory sequential pipeline.}\end{figure}

\subsection{Falsifiable hypotheses and staged evaluation}
The interaction-centric framework leads to testable hypotheses about physical inference, transfer and control. First, controlled action variation should improve inference of persistent physical properties relative to an equal-budget static dataset. Second, sensor-aware physical latent spaces should improve transfer when the target sensor observes the required state variables, but not when the target has an incompatible measurement null space. Third, action-conditioned world-model ranking should improve contact-sensitive task performance beyond a reactive controller only when its predictive uncertainty is calibrated and the planner operates within supported interventions. Fourth, a multi-rate architecture should reduce adverse contact events compared with a monolithic policy at the same nominal model capacity when feedback deadlines are shorter than deliberative inference. Fifth, hybrid sensing should outperform a single modality when their complementary information is necessary for the task, but may be inferior under matched cost or bandwidth when the additional observations are redundant.

Validate measurement and property inference before testing transfer, action ranking and closed-loop control. Reserve independent physical trials for each stage.

\section{Conclusion}
Tactile intelligence depends on the physical interactions through which evidence is obtained. A local deformation image, distributed pressure measurement and resultant wrench constrain different aspects of contact; their utility depends on the task and embodiment. The reviewed literature connects active exploration and grasp correction to contemporary pretrained representations and action-conditioned prediction. The central open question is whether these models retain enough physical information to choose better interventions under unfamiliar contact conditions. Answering it requires independent measurements, controlled comparisons and closed-loop tests that account for uncertainty, response deadlines and transfer across sensors and bodies.
\section*{Declarations}

\paragraph{Use of generative AI.} ChatGPT (GPT-6.2) was used to assist with manuscript drafting, editing, literature organization and conceptual diagrams.

\end{document}